%% file: main.tex
\documentclass{article}
\usepackage{iclr2027_conference,times}
\input{math_commands.tex}

\usepackage[utf8]{inputenc}
\usepackage[T1]{fontenc}
\usepackage{microtype}
\usepackage{amsmath,amssymb,amsfonts,mathtools}
\usepackage{amsthm}
\usepackage{graphicx}
\usepackage{booktabs}
\usepackage{multirow}
\usepackage{tabularx}
\usepackage{float}
\usepackage{hyperref}
\usepackage{axym-links}
\usepackage{url}
\usepackage{cleveref}
\usepackage{xcolor}
\newcommand{\rev}[1]{#1}

\newtheorem{definition}{Definition}
\newtheorem{proposition}{Proposition}

\newcolumntype{L}[1]{>{\raggedright\arraybackslash}p{#1}}
\newcolumntype{Y}{>{\raggedright\arraybackslash}X}

\title{The Hierarchical Data Hypothesis:\\Testing Coarse-to-Fine Organization\\in Data Distributions}
\author{Davide Wiest\\
Axym Labs\\
Department of Computer Science, TU Darmstadt}
\iclrfinalcopy

\newif\ifapps \appstrue
\newif\ifhcsc \hcsctrue

\begin{document}
\maketitle
\lhead{Preprint}

\begin{abstract}
\input{abstract}
\end{abstract}
\publicationcode{https://github.com/Axym-Labs/hierarchical-data-hypothesis}
\publicationprojectpage{https://axym.org/work/hierarchical-data-hypothesis/}
\publicationcorrespondence{dw@axym.org}
\makepublicationlinks

\input{sections/01_introduction}
\input{sections/02_hypothesis}
\input{sections/03a_testing}
\input{sections/03b_results}
\input{sections/04_applications}
\input{sections/05_related_work}
\input{sections/06_conclusion}

\subsubsection*{AI use statement}
Generative AI tools provided minor assistance across the workflow, with major
contributions to scripting and writing programs. They assisted with literature
search, conceptual and methodological critique, formalization and proofs,
experimental design, implementation, figure development, and manuscript
drafting. The author comprehensively validated the mathematical arguments,
code, experiments, results, citations, and prose and takes responsibility for
the final content.

\subsubsection*{Reproducibility statement}
The appendices contain complete proofs, estimator details, sensitivity and
calibration analyses. The implementation, with unit tests and examples,
is available at \url{https://github.com/Axym-Labs/hierarchical-data-hypothesis};
data and model sources, revisions, preprocessing, and usage terms are recorded
in its DATA\_PROVENANCE.md; raw third-party data and derived
representations of individual examples are not redistributed.

\bibliography{references}
\bibliographystyle{iclr2027_conference}

\appendix
\input{appendices/a_proofs}
\input{appendices/b_secondary_analysis}

\input{appendices/c_experimental_details}
\input{appendices/d_supplementary_results}
\input{appendices/e_rebuttal_analyses}

\end{document}

%% file: math_commands.tex
\usepackage{amsmath,amsfonts,bm}

\def\eqref#1{equation~\ref{#1}}
\def\1{\bm{1}}

\DeclareMathAlphabet{\mathsfit}{\encodingdefault}{\sfdefault}{m}{sl}
\SetMathAlphabet{\mathsfit}{bold}{\encodingdefault}{\sfdefault}{bx}{n}

%% file: abstract.tex
\rev{Coarse-to-fine organization of data is assumed by many methods,
from hierarchical output layers and tree-structured priors to hyperbolic
embeddings and hierarchical self-supervised learning, yet it has not been
tested on the data distributions themselves. We state it as the
\emph{hierarchical data hypothesis}: broad categories capture what their
subcategories share, each finer subdivision adds new variation while
subcategories of one category remain more alike than those of different
categories, and this pattern repeats across scales.

We test it one parent--child relation at a time: without fitting a model, we
compare the distributions of child categories with the energy distance
and ask whether the parents group their children better than random
regroupings of the same sizes.

The hypothesis holds broadly in images, text, speech, and wrist
accelerometry (18 of 22 relation--representation pairs), in raw inputs and pretrained
representations, often at two successive scales of one taxonomy. The test can
also fail: accelerometer recordings are organized by activity but not by
the wearer, and the language of spoken digits groups the
digit words no better than a random split.\ifapps{} The organization also shows in learning:
exactly where the test detects it, classifiers' errors stay substantially
within the parent category\ifhcsc{}, hierarchical self-supervised methods can
benefit\fi{}, and a label-free objective built from the energy distance
repairs its late-block loss in DINOv2-L.\fi{} Real-world data are thus
structured not only in where they lie, as the manifold hypotheses describe,
but also in how their categories relate across scales\ifapps{}, and this
structure shapes what models learn\fi.}

%% file: sections/01_introduction.tex
\section{Introduction}
\label{sec:intro}

Real-world variation is resolved in stages. Cats share properties that
distinguish them from dogs; within cats, big cats and domestic cats retain
common structure, while lions differ from tigers, and Persians from Siamese,
in finer ways. Refinement in this example does more than partition a population: it exposes variation hidden at
a coarser level, and the refined distributions remain related through structure shared
within their parent.

\begin{figure}[t]
  \centering
  \includegraphics[width=\textwidth]{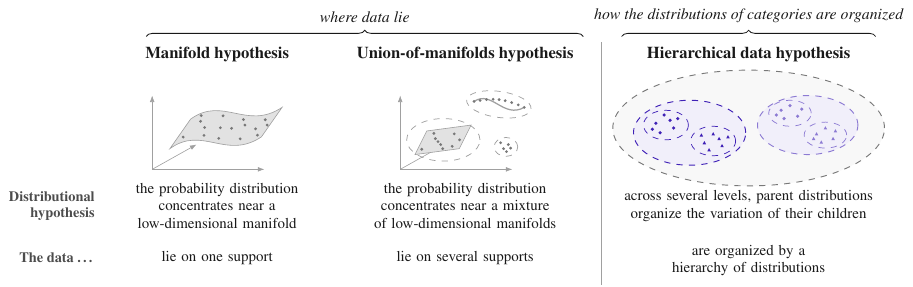}
  \caption{\rev{Hypotheses about where data lie and about how they are
  organized. The manifold and union-of-manifolds hypotheses concern the
  support: one low-dimensional manifold, or several. The hierarchical data
  hypothesis concerns how the distributions of categories relate. In the right panel,
  the two children of each parent (small contours) differ from each other,
  yet lie closer to each other than to the children of the other parent: the
  parents (large contours) organize the variation of their children, and the
  root distribution (outer contour) contains both. The hypothesis makes no assumption
  about the support and complements the geometric hypotheses.}}
  \label{fig:lead}
\end{figure}

We propose the following distributional hypothesis:
\begin{quote}
Real-world data distributions admit coarse-to-fine organizations in which parent distributions
capture structure shared by their descendants, while successive refinements
introduce additional variation that remains structured within each parent.
This organization occurs at multiple scales.
\end{quote}
We call this statement the \emph{\rev{hierarchical data hypothesis}}.

\rev{Coarse-to-fine organization is assumed throughout machine learning.
Hierarchical output layers factorize predictions along a tree
\citep{morin2005hierarchical}; tree-structured priors share statistical
strength between related classes
\citep{salakhutdinov2013hierarchical,srivastava2013tree}; classifiers trade
specificity for accuracy along a semantic hierarchy \citep{deng2012hedging}
or are trained to make better mistakes
\citep{bertinetto2020making,zeng2023structured}; hyperbolic embeddings are
adopted because data are taken to be hierarchical
\citep{nickel2017poincare,khrulkov2020hyperbolic}; and self-supervised and
generative models discover hierarchical prototypes or trees
\citep{li2021prototypical,guo2022hcsc,manduchi2023treevae}. To our
knowledge, this assumption has never been tested on the data distributions
themselves: existing evidence concerns learned features or fitted models
\citep{park2025geometry,khrulkov2020hyperbolic,sclocchi2025phase}, where
hierarchy can reflect a training objective or an architecture as much as the
data. A test on the data distributions, made without fitting a model, shows before any
model is trained whether finer labels reveal new variation that coarser
labels organize better than chance, at which scales, and where this fails.}

\rev{The hypothesis also complements what is established about the geometry
of data. Image data have low intrinsic dimension
\citep{pope2021intrinsic}, which varies across classes, consistent with a
union of class manifolds \citep{brown2023union}. These results concern the
supports of the classes, that is, where data lie. How the distributions of
categories at successive levels of a taxonomy are organized with respect to
one another is the subject of the hierarchical data hypothesis. Because it concerns
probability mass rather than supports, it covers full-dimensional and
discrete distributions as well.}

\rev{To our knowledge, this work is the first systematic test of whether
data distributions are organized coarse-to-fine along the taxonomies supplied with
them. The energy distance \citep{szekely2013energy,lyons2013distance} splits
the variation among child classes, without a density model, into a part
already resolved by their parents and a part that first appears at the
children, and a model-free hypothesis test asks whether the parents organize
it better than random parents would.\ifapps{} The organization predicts where
classifiers err (\cref{sec:learners})\ifhcsc{} and where hierarchical
self-supervised learning helps (\cref{sec:hcsc})\fi, and the energy distance yields a
label-free objective that repairs a late-block loss of hierarchical
organization in DINOv2-L (\cref{sec:repair}).\fi}

%% file: sections/02_hypothesis.tex
\section{\rev{The hierarchical data hypothesis}}
\label{sec:framework}

\rev{The hypothesis concerns complete class-conditional distributions, so we
compare them with the energy distance. It is a metric on distributions,
computed from pairwise sample distances without a density model or tuning,
and is exactly decomposable across the levels of a hierarchy (proofs in
\cref{app:proofs}).}

\subsection{Hierarchies of conditional distributions}

\rev{\paragraph{Terminology.} A \emph{hierarchy} is a sequence of nested
labels \(C_0\prec C_1\prec\cdots\prec C_L\), from a constant root label
\(C_0\) to the finest labels \(C_L\), the \emph{leaves}. A \emph{class} at
level \(j\) is a value \(c\) of \(C_j\), a category at that level of the
hierarchy (not only a leaf label used for classification), and its \emph{distribution} \(P_{j,c}\) is the
distribution of the data given that class. \emph{Relation} \(j\) links the
\(K_j\) classes at level \(j-1\), the \emph{parents}, with the \(m_j\) classes
at level \(j\), the \emph{children}. Each child \(c\) has one parent
\(\mathrm{pa}(c)\); children of the same parent are \emph{siblings}. The
\emph{supplied} hierarchy comes with the data, typically a taxonomy such as
WordNet or a product catalogue. A \emph{random} hierarchy
reassigns the children of a relation to parents uniformly at random while
keeping the number of children of every parent. Distributions are compared in a fixed
\emph{representation}: raw inputs or features of a pretrained encoder. The
scales of the hypothesis are the levels of the hierarchy.}

Formally, \(X\sim P\) takes values in a metric space \((\mathcal X,d)\) of
strong negative type, and each \(C_{j-1}\) is a function of \(C_j\). With
\(\pi_{j,c}=\Pr(C_j=c)\) and \(v=\mathrm{pa}(c)\), the law of total
probability makes every parent distribution the mixture of its children's distributions:
\begin{equation}
  P_{j-1,v}
  =\sum_{c:\,\mathrm{pa}(c)=v}
    \omega_{c\mid v}P_{j,c},
  \qquad
  \omega_{c\mid v}=\frac{\pi_{j,c}}{\pi_{j-1,v}}.
  \label{eq:parent-mixture}
\end{equation}

\subsection{Variation revealed at each relation}

For distributions \(P\) and \(Q\) with finite first moments and independent
\(X,X'\sim P\), \(Y,Y'\sim Q\), the energy distance is
\begin{equation}
 \mathcal E(P,Q)
 =2\,\mathbb E d(X,Y)
  -\mathbb E d(X,X')
  -\mathbb E d(Y,Y').
 \label{eq:energy-distance}
\end{equation}
On a space of strong negative type it admits an injective map
\(P\mapsto\mu_P\) into a Hilbert space \(\mathcal H\) with
\(\mathcal E(P,Q)=2\lVert\mu_P-\mu_Q\rVert_{\mathcal H}^2\)
\citep{szekely2013energy,lyons2013distance,sejdinovic2013equivalence}. We
call \(\mu_P\) the \emph{mean embedding} of \(P\); by \cref{eq:parent-mixture},
a parent's embedding is the weighted mean of its children's embeddings. Let
\(\mu_{j,c}\) embed a child distribution, \(\mu_{j-1,\mathrm{pa}(c)}\) its parent distribution,
and \(\mu_0\) the root distribution. The variation among child distributions and the part of it
that first appears at the children are
\begin{equation}
 V_j=\sum_c\pi_{j,c}\lVert\mu_{j,c}-\mu_0\rVert_{\mathcal H}^2,
 \qquad
 I_j=\sum_c\pi_{j,c}\lVert\mu_{j,c}-\mu_{j-1,\mathrm{pa}(c)}\rVert_{\mathcal H}^2 .
 \label{eq:innovation-energy}
\end{equation}
They obey the law of total variance \(V_j=V_{j-1}+I_j\)
(\cref{prop:tree-energy}), and both are weighted sums of pairwise energy
distances among the child distributions, \(I_j\) over sibling pairs only
(\cref{prop:weighted-energy}). The \emph{innovation fraction}
\begin{equation}
  F_j=I_j/V_j
  \label{eq:energy-coherence}
\end{equation}
is the share of variation among the child distributions that is not already resolved
by their parents.

\subsection{The refinement profile}

With equal child weights, a random hierarchy has expected innovation fraction
\(t_j=(m_j-K_j)/(m_j-1)\) (\cref{prop:random-baseline}). The supplied parents
organize their children better than random parents exactly when
\(F_j<t_j\), and we measure this by the \emph{adjusted parent organization}
\[
 A_j=1-F_j/t_j ,
\]
which is algebraically the degrees-of-freedom-adjusted \(R^2\) of a
categorical parent factor \citep{karch2020adjusted}: \(A_j=0\) for the random
expectation and \(A_j=1\) when siblings have identical distributions. The
\emph{refinement profile} of relation \(j\) is \((V_j,F_j,A_j)\)
(\cref{tab:notation}). \rev{The hypothesis requires that the children reveal
new variation and that the supplied parents organize it. The first holds
whenever the child distributions differ, so its empirical content is the size of
\(F_j\). The second we test. Under the null hypothesis
that the supplied parents are a random grouping of the children into groups
of the same sizes, \(A_j\) of the supplied hierarchy is distributed as
\(A_j\) of random hierarchies, and we reject the null when the supplied
\(A_j\) is atypical among them. As a secondary, discrete statistic we also report the
\emph{nearest-parent accuracy} \(\mathrm{acc}_j\), the fraction of children
whose distribution is closer to the distribution of their own parent, with the child removed,
than to the distribution of every other parent,
\(\mathcal E(P_c,P_{\mathrm{pa}(c)}^{-c})<\min_{v\neq\mathrm{pa}(c)}\mathcal E(P_c,P_v)\);
children without siblings are excluded.}

\rev{\begin{table}[h]
\centering
\small
\caption{The quantities reported for relation \(j\).}
\label{tab:notation}
\begin{tabularx}{\textwidth}{@{}l L{0.36\textwidth} Y@{}}
\toprule
Quantity & Estimated from & Meaning\\
\midrule
\(V_j\) & all pairwise energy distances among child distributions & variation among the child distributions\\
\(F_j=I_j/V_j\) & sibling pairs relative to all pairs & share of that variation that is new at the children\\
\(A_j=1-F_j/t_j\) & \(F_j\), \(m_j\), \(K_j\) & parent organization beyond the average random hierarchy (adjusted \(R^2\))\\
\(\mathrm{acc}_j\) & distances from each child to every parent distribution & fraction of children nearest to their own parent\\
\bottomrule
\end{tabularx}
\end{table}}

\begin{definition}[Multiscale conditional refinement]
\label{def:mcr}
\rev{A relation shows \emph{structured refinement} when its child distributions differ
(\(F_j>0\)) and the supplied hierarchy is atypically organized: a
one-sided permutation test of \(A_j\) against random hierarchies with the
same group sizes rejects (\cref{sec:randomization}).} A hierarchy shows \emph{multiscale conditional
refinement} when at least two of its relations show structured refinement.
\end{definition}

Multiscale conditional refinement is the formal, distributional counterpart
of the \rev{hierarchical data} hypothesis. \rev{It is stated relation by
relation because a hierarchy is the sequence of its relations: each parent
distribution is the mixture of the distributions of its children, and the variation among the
leaf distributions is the sum of the innovations of all relations
(\cref{prop:tree-energy}). The multiscale clause is the statement about the
hierarchy as a whole.}

%% file: sections/03a_testing.tex
\section{Testing the hypothesis}
\label{sec:criterion}

\rev{\subsection{Estimation and the criterion}

We estimate all pairwise energy distances among child distributions by unbiased
U-statistics on disjoint, leaf-balanced blocks of observations, average the
distance matrices over blocks, and insert the average into the pairwise forms
of \(V_j\) and \(I_j\). These forms weight every child distribution at relation \(j\)
by \(1/m_j\), because we estimate variation among class distributions, not among
observations; the weights are set anew at each relation, so profiles of
different relations are not additive. Approximate 95\% intervals for \(A_j\) come from a
stratified delete-one jackknife over observations; they describe repeated
sampling of observations from the fixed classes (\cref{app:details}).}

\rev{\subsection{Testing atypicality}
\label{sec:randomization}

We test each relation at level \(p<0.01\). The one-sided test rejects exactly when \(A_j\) of the
supplied hierarchy exceeds the 99th percentile of \(A_j\) over random
hierarchies with the same group sizes. We estimate this distribution from
2{,}000 random hierarchies, recomputing \(A_j\) from the same estimated
distance matrix, and form the permutation \(p\)-value
\(p=(1+\#\{\text{random}\geq\text{supplied}\})/2001\). We also report the
\(z\)-score of \(A_j\) among the random hierarchies and, as a secondary
statistic, \(\mathrm{acc}_j\) against its own random distribution.}

\subsection{\rev{Data, representations, and hierarchies}}
\label{sec:experiments}

\rev{\paragraph{Hierarchies.} All hierarchies come from released metadata or
deterministic WordNet paths and are fixed before any distance is measured.
CIFAR-100 provides an official superclass--class relation
\citep{krizhevsky2009cifar}. ImageNet-1k and ImageNet-R
\citep{deng2009imagenet,hendrycks2021many} classes define coarse--middle and
middle--class relations from their WordNet paths \citep{miller1995wordnet}.
Amazon Reviews 2023 supplies an Electronics category hierarchy
\citep{hou2026amazon}, and the DBpedia ontology a hierarchy of 9, 70, and 219
classes of Wikipedia articles \citep{lehmann2015dbpedia}. FGVC-Aircraft has 30 manufacturers, 70 families, and
100 variants \citep{maji2013aircraft}. Spiking Heidelberg Digits (SHD)
contains English and German spoken digits with a language--digit--speaker
hierarchy of 2, 20, and 240 classes \citep{cramer2020heidelberg}; HD audio
contains the raw recordings of the same corpus. Capture-24
\citep{chan2024capture24} contains wrist-worn accelerometry of 151
participants annotated with ten activities. A leaf distribution is one participant
performing one activity, so participant and activity are two alternative
parents of the same leaf distributions.

\paragraph{Representations.} Each dataset is measured in a fixed
representation of its raw input (CIFAR-100 8-by-8 luminance block means,
32-by-32 RGB, 64-bin hashed word counts for Amazon and DBpedia, spike histograms for SHD),
in a pretrained encoder (DINOv2-L, Qwen3-Embedding-4B, HuBERT-base, harnet10;
\citealp{oquab2024dinov2,zhang2025qwen3embedding,hsu2021hubert,yuan2024self}),
or in both; details are in \cref{app:details}.}

%% file: sections/03b_results.tex
\begin{figure}[t]
  \centering
  \includegraphics[width=\textwidth]{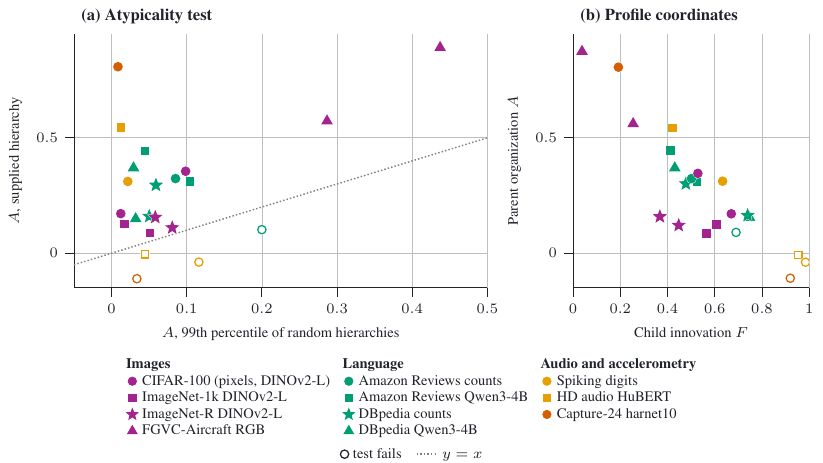}
  \caption{\rev{\textbf{Structured refinement across the 22 relations of
  \cref{tab:main-results}.} (a) The atypicality test of \cref{def:mcr}: \(A\)
  of the supplied hierarchy against its 99th percentile over 2{,}000 random
  hierarchies with the same group sizes (independent draw,
  \cref{app:stronger}); above the dotted line, the test passes. (b) Profile
  coordinates: parent organization \(A\) against child innovation \(F\). Hollow: the test fails. Values and intervals: \cref{tab:main-results}.}}
  \label{fig:refinement-profiles}
\end{figure}

\begin{table}[t]
\centering
\small
\caption{\textbf{Main results.} \rev{Variation \(V\) among the child distributions, innovation fraction \(F\), and adjusted
parent organization \(A\) with its 95\% jackknife interval
(\cref{sec:criterion}). \(z(A)\): position of \(A\) among 2{,}000 random
hierarchies; acc.\ and null q99: nearest-parent accuracy and its 99th
percentile under random hierarchies; both from an independent draw
(\cref{app:stronger}). \checkmark: the permutation test on \(A\) gives
\(p<0.01\) (\cref{def:mcr}).}}
\label{tab:main-results}
\setlength{\tabcolsep}{3pt}
\begin{tabular}{@{}llrrlrrrc@{}}
\toprule
Data and representation & Child / parent & \(V\) & \(F\) & \(A\) [95\% CI] & \rev{\(z(A)\)} & \rev{acc.} & \rev{null q99} & \rev{pass}\\
\midrule
CIFAR-100 pixels & class / superclass & .078 & .529 & .346 [.324,.368] & 9.6 & 0.29 & 0.12 & \checkmark\\
CIFAR-100 DINOv2-L & class / superclass & .123 & .670 & .171 [.169,.173] & 35.3 & 0.65 & 0.08 & \checkmark\\
ImageNet-1k DINOv2-L & middle / coarse & .141 & .566 & .086 [.079,.092] & 3.9 & 0.14 & 0.11 & \checkmark\\
ImageNet-1k DINOv2-L & class / middle & .203 & .606 & .124 [.121,.127] & 16.9 & 0.39 & 0.03 & \checkmark\\
Amazon counts & middle / coarse & .0032 & .690 & .090 [.050,.130] & 1.4 & 0.43 & 0.30 & --\\
Amazon counts & category / middle & .0051 & .502 & .323 [.288,.358] & 9.1 & 0.24 & 0.08 & \checkmark\\
Amazon Qwen3-4B & middle / coarse & .021 & .524 & .309 [.301,.318] & 7.8 & 0.77 & 0.33 & \checkmark\\
Amazon Qwen3-4B & category / middle & .030 & .412 & .444 [.436,.453] & 24.6 & 0.59 & 0.10 & \checkmark\\
\rev{DBpedia counts} & \rev{middle / coarse} & \rev{.030} & \rev{.739} & \rev{.164 [.152,.176]} & \rev{8.1} & \rev{0.76} & \rev{0.37} & \rev{\checkmark}\\
\rev{DBpedia counts} & \rev{class / middle} & \rev{.040} & \rev{.478} & \rev{.301 [.288,.313]} & \rev{12.8} & \rev{0.45} & \rev{0.06} & \rev{\checkmark}\\
\rev{DBpedia Qwen3-4B} & \rev{middle / coarse} & \rev{.071} & \rev{.748} & \rev{.154 [.150,.158]} & \rev{11.3} & \rev{0.81} & \rev{0.42} & \rev{\checkmark}\\
\rev{DBpedia Qwen3-4B} & \rev{class / middle} & \rev{.088} & \rev{.431} & \rev{.369 [.365,.374]} & \rev{31.9} & \rev{0.66} & \rev{0.07} & \rev{\checkmark}\\
Aircraft RGB & family / maker & .314 & .255 & .561 [.505,.617] & 5.1 & 0.18 & 0.09 & \checkmark\\
Aircraft RGB & variant / family & .260 & .038 & .874 [.795,.953] & 4.5 & 0.11 & 0.07 & \checkmark\\
SHD Hellinger & word / language & .065 & .984 & $-$.039 [$-$.042,$-$.036] & $-$1.1 & 0.20 & 0.75 & --\\
SHD Hellinger & speaker / word & .182 & .633 & .312 [.305,.319] & 37.2 & 0.37 & 0.09 & \checkmark\\
ImageNet-R DINOv2-L & middle / coarse & .106 & .447 & .121 [.104,.137] & 3.1 & 0.18 & 0.11 & \checkmark\\
ImageNet-R DINOv2-L & class / middle & .135 & .368 & .159 [.144,.173] & 6.4 & 0.46 & 0.08 & \checkmark\\
\rev{HD audio HuBERT} & \rev{digit / language} & \rev{.139} & \rev{.954} & \rev{$-$.007 [$-$.009,$-$.004]} & \rev{$-$0.3} & \rev{0.40} & \rev{0.80} & \rev{--}\\
\rev{HD audio HuBERT} & \rev{speaker / digit} & \rev{.242} & \rev{.421} & \rev{.542 [.537,.548]} & \rev{106.5} & \rev{0.96} & \rev{0.09} & \rev{\checkmark}\\
\rev{Capture-24 harnet10} & \rev{cell / participant} & \rev{.128} & \rev{.920} & \rev{$-$.108 [$-$.111,$-$.106]} & \rev{$-$8.2} & \rev{0.00} & \rev{0.02} & \rev{--}\\
\rev{Capture-24 harnet10} & \rev{cell / activity} & \rev{.128} & \rev{.192} & \rev{.806 [.801,.811]} & \rev{274.6} & \rev{0.74} & \rev{0.14} & \rev{\checkmark}\\
\bottomrule
\end{tabular}
\end{table}

\subsection{Refinement adds and organizes variation differently at each scale}
\label{sec:results}

ImageNet-R exhibits structured refinement at both WordNet relations in the
full DINOv2-L representation (\cref{tab:main-results}). At both scales, the
child distributions reveal additional variation, and the supplied parents organize it
better than almost all random hierarchies \rev{(\(z(A)=3.1\) and \(6.4\);
the nearest-parent accuracy of the class/middle relation is 0.46 against a
random 99th percentile of 0.08).}

FGVC-Aircraft also satisfies the criterion at two scales but allocates its
variation differently: most new variation appears at the coarser relation
(\(F=0.255\) against 0.038), while families organize their variants more
strongly than manufacturers organize their families (\(A=0.874\) against 0.561).

The Spiking Heidelberg Digits dataset shows why innovation and organization
are separate concepts. From word to speaker, speakers introduce substantial
variation that is organized within words (\(F=0.633\), \(A=0.312\),
\(z(A)=37.2\)). From language to word, words account for nearly all visible
variation (\(F=0.984\)), \rev{but the language attribute provides no more
organization than a random split: \(A=-0.039\) lies at the 4th percentile of
all random splits of the same sizes, and only 4 of 20 words are closer to their own
language than to the other (random splits: 49\% on average).}
\rev{The same results hold in the raw recordings represented by HuBERT, a
model trained on speech: speakers are organized within digits
(\(z(A)=106.5\)), and language organizes nothing (\(A=-0.007\),
\(z(A)=-0.3\)). Capture-24 separates two parents of the same distributions. Activity
organizes the participant--activity distributions (\(A=0.806\), \(z(A)=274.6\)), but
participant identity organizes them less than a random grouping does
(\(A=-0.108\), \(z(A)=-8.2\)).}

\subsection{The pattern recurs across datasets and representations}
\label{sec:pattern}

\rev{Structured refinement holds in 18 of the 22 relation--representation
pairs of \cref{tab:main-results} (\cref{fig:refinement-profiles}), including CIFAR-100 in both 8-by-8
luminance block means and DINOv2-L. Five datasets are organized at two
successive relations: ImageNet-1k and ImageNet-R in DINOv2-L, Aircraft in
32-by-32 RGB, Amazon Reviews in Qwen3-Embedding-4B, and DBpedia in both
hashed counts and Qwen3-Embedding-4B. Besides the failures discussed above,
the coarse Amazon relation in hashed counts fails (\(p=0.08\)), although its
nearest-parent accuracy exceeds that of random hierarchies. With 20{,}000 random
hierarchies, every passing \(p\)-value is at most 0.0008, below the
Bonferroni threshold of 0.0018 for the 28 reported relations, so no
conclusion depends on the number of tests.
Neither nested clusters nor a flat union of classes describes the typical
relation: nested clusters would add little new variation (\(F\approx0\)), and
a flat union would leave it unorganized (\(A\approx0\)). In 15 of the 22
pairs, \(F\) is 0.25 to 0.69 with \(A>0\): most variation among the
children is new, and the parent still organizes it.}

\rev{\paragraph{Representation controls.} The profile is a property of the
chosen representation, and the test registers organization of any origin:
raw inputs are already organized on CIFAR-100, ImageNet-1k, Aircraft, and
Amazon, largely through colour (a 64-bin colour histogram reaches CIFAR-100
\(z(A)=15.8\), against 12.8 for RGB; \cref{app:controls}). Passing the test
therefore does not identify the source of the organization, but its strength
separates the sources: at block 20 of DINOv2-L, \(z(A)\) exceeds its value in
raw pixels, the colour histogram, and a randomly initialized network in all
seven image relations, and nearest-parent accuracy and linear probes rise
with depth in DINOv2-L and Qwen3-4B (\cref{fig:depth}). DINOv2 was trained
without labels, so this organization arises without supervision by the
hierarchy. On ImageNet-R, whose renditions vary style, it appears only in
later blocks, and the RGB row of \cref{tab:representation-sensitivity} fails
the test at the coarse relation (\(z=0.9\)). In the last blocks, \(A\) falls while both probes
keep rising, because these blocks separate sibling classes
(\cref{app:controls,app:finetune}).}

%% file: sections/04_applications.tex
\providecommand{\XX}[1]{\textcolor{red}{#1}}
\rev{\section{Applications}
\label{sec:applications}

We now turn to what the hypothesis implies for learning. If it holds where
the test says it does, the test should predict where learners' errors stay within a parent
(\cref{sec:learners}), the formalism should be usable for training a
representation (\cref{sec:repair}), and the test should predict where methods
that impose a hierarchy help (\cref{sec:hcsc}).}

\rev{\subsection{Errors follow the organization of the data}
\label{sec:learners}

The profile is computed without any learner. To test whether it predicts
learner behaviour, we use the 15 relations measured in pretrained representations
(\cref{tab:main-results}; Aircraft in DINOv2-L, \cref{app:stronger}) and split every class into thirds: one third to compute the
profile, one to train a standard multinomial logistic-regression probe on the
leaf labels, and one to test it. The probe predicts a leaf class for every
test observation; at each relation, the true and the predicted child are the
ancestors of the true and the predicted leaf class in the supplied tree, and
an error stays \emph{within the parent} if the two children share their
parent. Wherever the test passes, the probe's errors stay within the parent more often than
chance (bootstrap intervals above zero). For example, 34\% of ImageNet-1k
DINOv2-L errors fall within the true middle-level parent against 1\% by
chance. Where the test finds no organization, the errors barely follow the
hierarchy: in Capture-24, 1.6\% of the errors stay with the true participant
against 0.6\% by chance, while 49\% stay with the true activity against 14\%,
for the same probe and the same errors. Random hierarchies show no
excess. The same holds for error severity
\citep{bertinetto2020making}, which measures how far a wrong prediction lies
from the truth in the supplied tree: the number of levels from the true child
up to the lowest common ancestor of the true and the predicted child. Both are
reported relative to chance, which depends only on the tree: a uniformly
random wrong child shares the true child's parent with probability
\((k-1)/(m-1)\) for a parent with \(k\) of the \(m\) children, and its
expected severity follows likewise. Across the 15 pairs, the atypicality of the supplied
hierarchy, \(z(A)\), predicts both the learner's within-parent excess
(Spearman 0.73, \(p=0.002\); 0.73 after controlling for probe accuracy) and
how much milder than chance its errors are (0.65, \(p=0.009\); 0.65), and so
does \(A\) (0.74 and 0.65); probe accuracy alone does not (0.16 and 0.24). The profile also gives tuning-free sharing weights for few-shot estimation of class-conditional distributions (\cref{prop:oracle-sharing}, \cref{app:shrinkage}).}

\begin{figure}[t]
  \centering
  \includegraphics[width=\textwidth]{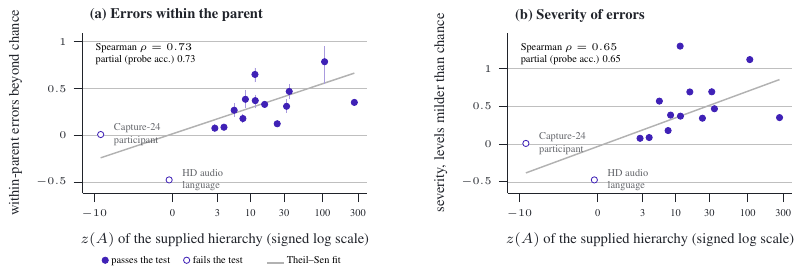}
  \caption{\rev{\textbf{The organization of the data predicts where and how
  badly a standard classifier errs.} Each point is one of 15
  relation--representation pairs in pretrained representations; \(z(A)\) is
  computed without any learner on one third of the data, and the errors are
  those of a linear probe trained and tested on the other two thirds. (a) Share of errors that stay within
  the true parent, minus its chance level (95\% bootstrap intervals over
  children). (b) Severity of the errors, counted in levels to the lowest
  common ancestor, below its chance level. The chance levels depend only on
  the tree. Lines: Theil--Sen fits on the signed-log scale.}}
  \label{fig:errors}
\end{figure}

\rev{\subsection{Repairing a representation with the energy distance}
\label{sec:repair}

The energy distance can also be used to extract a hierarchy from a
representation \citep{szekely2005hierarchical}. Energy agglomerative
clustering merges, at each step, the two clusters whose distributions are closest in
size-weighted energy distance, so it builds a hierarchy from the same distribution
distances on which the profile is computed. Cut to the sizes of the WordNet
levels, the extracted hierarchy can be compared with WordNet through the
share of held-out ImageNet-1k images that it places in their own WordNet
middle node (\cref{app:finetune}). Across depth, this agreement grows in every
pretrained image model we measured, except in the last blocks of DINOv2-L,
where it falls from .329 at block 23 to .294 at the output
(\cref{fig:repair}a).

We repair this regression by fine-tuning with an objective built from the
energy distance. For a point \(x\) and a distribution \(P_k\),
\(\mathcal E(\delta_x,P_k)=2\,\mathbb E\lVert x-Y\rVert-\mathbb E\lVert Y-Y'\rVert\)
with \(Y,Y'\sim P_k\); averaged over \(x\sim P_c\), it equals
\(\mathcal E(P_c,P_k)\) plus a constant, so it is the point-level form of the
distribution distances of \cref{sec:framework}. The objective is a softmax over
\(-\mathcal E(\delta_x,P_k)/0.1\): over the distributions of the point's siblings,
which rewards new variation within the parent, and over all parent distributions,
which rewards organization by the parent. The distributions are those of the hierarchy
extracted from the model's own features, re-extracted every epoch. We
fine-tune blocks 21--24 for four epochs on 64{,}000 ImageNet-1k training
images (three seeds). Neither the extraction nor the training uses labels or
the WordNet hierarchy, apart from the number of its nodes at each level.

\begin{figure}[t]
  \centering
  \includegraphics[width=\textwidth]{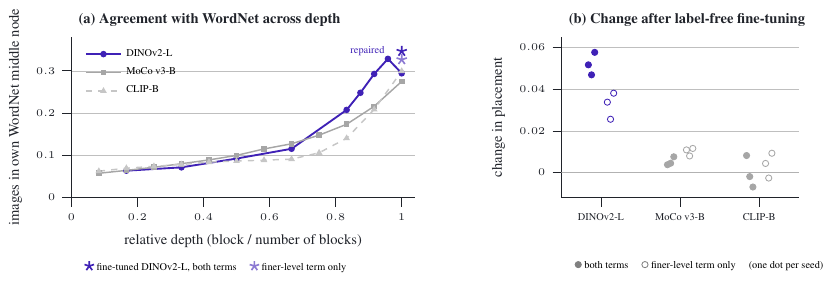}
  \caption{\rev{\textbf{A label-free objective built from the energy distance
  repairs a late-block loss of agreement with WordNet.} (a) Share of
  held-out ImageNet-1k images that the hierarchy extracted from the features
  places in their own WordNet middle node, across depth. Stars: DINOv2-L
  after fine-tuning its last four blocks (means of three seeds). (b) Change
  in this share after fine-tuning, one dot per seed; MoCo v3-B and CLIP-B,
  whose agreement does not fall in the last blocks, are controls.}}
  \label{fig:repair}
\end{figure}

The objective repairs the regression (\cref{fig:repair}): placement rises
from .294 to .346, above DINOv2-L's own block-23 value, and parent
organization rises on ImageNet-1k (\(A\) from .126 to .276) and on CIFAR-100
(.172 to .329), which is not used during fine-tuning, while the linear probe stays at
.80. We apply the same objective, with the same protocol, to MoCo v3-B and
CLIP-B. In both, agreement with WordNet rises up to the output, and most
steeply in the last blocks. Fine-tuning these blocks with the objective
raises \(A\) on ImageNet-1k (.320 to .399 and .541 to .593) but does not
increase agreement further: placement changes by less than .01 in every seed
(means \(+.005\) and \(.000\)) and falls on CIFAR-100 (\cref{app:finetune}).
Where the last blocks already increase agreement, the objective adds none;
where they lose it, as in DINOv2-L, it restores it. Outside the training domain (ImageNet-R), the leaf probe drops by 4 points
in DINOv2-L (one seed) and in CLIP-B.}

\ifhcsc
\input{sections/04c_hcsc_draft}
\else
\rev{\subsection{Hierarchical self-supervised learning}
\label{sec:hcsc}
This application will be added in a further revision during the discussion
period.}
\fi

%% file: sections/04c_hcsc_draft.tex
\rev{\subsection{Where hierarchical self-supervised learning helps}
\label{sec:hcsc}

Hierarchical self-supervised methods impose a learned hierarchy on a
representation. If the data are organized where the test says they are, such
a method should help at the parents the test finds organized, and not at the
parents it rejects. We fine-tune pretrained encoders on five datasets (six dataset--encoder pairs) with two
such methods, which use neither labels nor the supplied hierarchy: HCSC
\citep{guo2022hcsc}, which adds prototypes from hierarchical $k$-means to a
MoCo v2 objective, and HIRL \citep{xu2022hirl}, which makes each image
discriminate its path through the prototype tree from other paths
(\cref{app:hcsc}). We compare each with MoCo v2 alone over three seeds and read
out each supplied parent from the frozen features with a 1-shot linear probe.
Parents differ in their number of children, which alone changes this readout, so we
compare a method's gain at the supplied parent with its gain at 20
size-matched random groupings of the same children, the null of
\cref{sec:randomization}.

\begin{figure}[t]
  \centering
  \includegraphics[width=\textwidth]{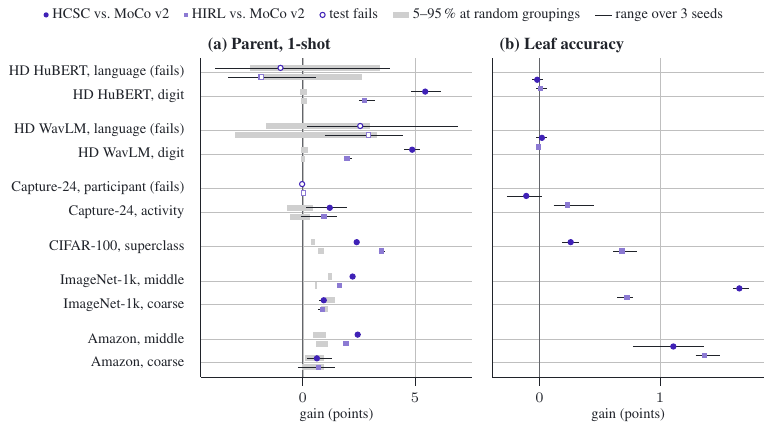}
  \caption{\rev{\textbf{The test predicts where hierarchical self-supervision
  does not help.} Gain of each method over MoCo v2 (markers: mean of three
  seeds; lines: range over seeds); upper sub-row HCSC, lower HIRL. (a)
  1-shot readout of the supplied parent; grey: 5--95\% of the gain at 20
  size-matched random groupings of the same children. (b) Leaf linear
  accuracy.}}
  \label{fig:hcsc}
\end{figure}

Where the test fails (spoken-digit language in HuBERT and WavLM, Capture-24
participant), neither method gains more than at a random grouping of the same
shape: at all three failing parents, the 1-shot gain lies within the random
range or, once (HIRL), just below it (\cref{fig:hcsc}). Where the test passes, the 1-shot gain
exceeds every random grouping at six of eight parents for both methods,
suggesting that the test is a necessary criterion but not sufficient by itself;
the
exceptions, the same for both methods, are the coarse levels of ImageNet-1k and
Amazon, the weakest passes (\(z(A)=10.3\) and 7.8). Leaf accuracy
follows the same pattern: it rises by 0.3 to 1.7 points on the three datasets
whose supplied relations all pass and changes by $-0.1$ to $0.2$ points on the three
with a failing relation.}

%% file: sections/05_related_work.tex
\section{Relation to prior work}
\label{sec:related}

\paragraph{\rev{Where data lie and how they are organized.}}
The manifold hypothesis explains why nonlinear coordinates can recover useful
low-dimensional structure
\citep{tenenbaum2000isomap,roweis2000lle,belkin2003laplacian} and becomes
statistically testable once geometric complexity is controlled
\citep{fefferman2016testing}. The union-of-manifolds hypothesis allows
disconnected components of different dimensions \citep{brown2023union}; the
CW-complex hypothesis further permits smooth cells of different dimensions to
meet along lower-dimensional boundaries \citep{wang2024cw}. \rev{These
hypotheses describe the support of the data. The hierarchical data hypothesis
is complementary: it concerns how the distributions of categories relate to
one another, on any support.}

\paragraph{Distances between distributions.}
DISCO \rev{and PERMANOVA} partition distance-based variation into within- and
between-group terms with multi-sample or permutation tests
\citep{rizzo2010disco,anderson2001permanova}; energy distance and maximum mean
discrepancy are linked through kernel embeddings of distributions
\citep{sejdinovic2013equivalence,muandet2017kernel,gretton2012kernel,moskvichev2026conditional}.
The joint between--within criterion of \citet{szekely2005hierarchical}
extends Ward's method to powers of Euclidean distance and uses that
decomposition to construct a hierarchy. We instead measure how the successive
levels of a supplied hierarchy resolve the variation among its class distributions and
evaluate it against random hierarchies; \(A\) is algebraically an adjusted
\(R^2\) \citep{karch2020adjusted}.

\rev{\paragraph{Hierarchy in data and representations.}
Label taxonomies have been related to visual similarity, for example GIST
statistics against WordNet depth and distance \citep{deselaers2011visual} and
class-pair image similarity against WordNet measures on CIFAR-100
\citep{brust2019semantics}. Learned features have been regularized toward
class trees \citep{zeng2023structured,zeng2025ot}. \citet{park2025geometry}
show that LLM unembeddings represent WordNet hierarchies as orthogonal
directions and polytopes; their object is a learned concept vector, ours is
the conditional data distribution in any metric space. To our knowledge, none of these
tests the organization of the class-conditional distributions themselves against
random hierarchies.}

%% file: sections/06_conclusion.tex
\section{Conclusion}
\label{sec:discussion}

\rev{We gave the hierarchical data hypothesis a
distributional form and a model-free hypothesis test against random
hierarchies. Coarse-to-fine organization is assumed by a wide range of methods
\citep{salakhutdinov2013hierarchical,deng2012hedging,bertinetto2020making,nickel2017poincare,guo2022hcsc};
the test shows where this assumption holds in the data and where it fails,
and quantifies the organization at each scale. Across images, text, speech,
and accelerometry, it holds in most of the relations we tested, in raw inputs
and in pretrained representations: real-world data are structured not only
in where they lie, as the manifold and union-of-manifolds hypotheses
describe, but also in how their categories relate across scales, and this
structure shapes what models learn.

\paragraph{Implications and outlook.} Organization favors sharing information
among descendants, whereas new variation requires specialization. The test
therefore indicates, before any model is trained, at which levels of a
taxonomy hierarchy-aware losses, hierarchical evaluation, coarse-label
fallbacks, or generative models that share parameters along a tree are
warranted, and where a named attribute should not be treated as a parent.
Learners that induce their own
hierarchy can be evaluated with the same test on held-out data
(\cref{app:selection}), and the energy distances of the formalism can serve
as training objectives beyond the repair of \cref{sec:repair}. For dataset
design, the test turns the choice of a taxonomy into an empirical question:
whether supplying a level can help learners is decided by the data, and can be
checked before training.

\paragraph{Limitations.} We test hierarchies supplied with the data; a
selected hierarchy must be evaluated on data not used to select it. The
profile is a property of the chosen representation, and passing the test
does not identify where the organization comes from (\cref{sec:pattern}).
Our data cover images, text, speech, and accelerometry; other modalities
and taxonomies remain to be tested.}

%% file: appendices/a_proofs.tex
\section{Proofs}
\label{app:proofs}

\rev{This appendix states and proves the three identities used in
\cref{sec:framework}. Throughout, \(\kappa_j=1-F_j\) denotes the share of
child-distribution variation already resolved by the parents.}

\begin{proposition}[Scale-wise distribution-variance decomposition]
\label{prop:tree-energy}
For every finite hierarchy,
\[
  V_j=V_{j-1}+I_j,
  \qquad
  V_L=\sum_{j=1}^{L}I_j.
\]
\end{proposition}

\begin{proposition}[Exact energy representation]
\label{prop:weighted-energy}
At one relation, index the \(m\) child distributions by \(a\), write
\(\operatorname{pa}(a)\) for their parents, and abbreviate
\(\pi_a=\pi_{j,a}\) and
\(\pi_v=\sum_{a:\operatorname{pa}(a)=v}\pi_a\). Then
\begin{align}
 V_j
 &=\frac12\sum_{a<b}\pi_a\pi_b\mathcal E(P_a,P_b),\notag\\
 I_j
 &=\frac12\sum_v\frac{1}{\pi_v}
   \sum_{\substack{a<b\\
   \operatorname{pa}(a)=\operatorname{pa}(b)=v}}
   \pi_a\pi_b\mathcal E(P_a,P_b).
 \label{eq:hierarchy-dispersion}
\end{align}
\end{proposition}

\begin{proposition}[Random-hierarchy baseline]
\label{prop:random-baseline}
Give the \(m_j\) child distributions equal probability. Conditional on their mean
embeddings, the random assignment \(G\) satisfies
\[
 \mathbb E_G[I_j(G)]=\frac{m_j-K_j}{m_j-1}V_j,
 \qquad
 \mathbb E_G[\kappa_j(G)]=\frac{K_j-1}{m_j-1}.
\]
\end{proposition}

\begin{proof}[Proof of \cref{prop:tree-energy}]
Fix level \(j\), let \(v=\operatorname{pa}(c)\), and decompose the displacement
of child \(c\) from the root as
\[
 \mu_{j,c}-\mu_{0,\varnothing}
 =\bigl(\mu_{j,c}-\mu_{j-1,v}\bigr)
  +\bigl(\mu_{j-1,v}-\mu_{0,\varnothing}\bigr)
 =\delta_{j,c}+r_v.
\]
After squaring and weighting, the only non-additive term is
\[
 2\sum_v\sum_{c\in\operatorname{ch}(v)}
 \pi_{j,c}\langle\delta_{j,c},r_v\rangle_{\mathcal H}.
\]
For each parent \(v\), mixture linearity gives
\[
 \sum_{c\in\operatorname{ch}(v)}\pi_{j,c}\delta_{j,c}
 =\pi_{j-1,v}
 \left(\sum_c\omega_{c\mid v}\mu_{j,c}-\mu_{j-1,v}\right)=0.
\]
Hence every parent-specific cross term vanishes. The squared child
displacements sum to \(I_j\), while
\(
\sum_v\pi_{j-1,v}\lVert r_v\rVert_{\mathcal H}^2=V_{j-1}
\).
Therefore \(V_j=V_{j-1}+I_j\). Since \(V_0=0\), applying this identity for
\(j=1,\ldots,L\) yields \(V_L=\sum_{j=1}^LI_j\).
\end{proof}

\begin{proof}[Proof of \cref{prop:weighted-energy}]
For vectors \(z_1,\ldots,z_m\) with weights \(w_a\geq0\),
\(\sum_aw_a=1\), and mean \(\bar z=\sum_aw_az_a\), direct expansion gives
\[
 \sum_aw_a\lVert z_a-\bar z\rVert^2
 =\sum_aw_a\lVert z_a\rVert^2-\lVert\bar z\rVert^2
 =\sum_{a<b}w_aw_b\lVert z_a-z_b\rVert^2.
\]
Apply this identity globally to \(z_a=\mu_{P_a}\) and \(w_a=\pi_a\). Since
\(\mathcal E(P_a,P_b)=2\lVert\mu_{P_a}-\mu_{P_b}\rVert^2\), the result is
\[
 V_j=\frac12\sum_{a<b}\pi_a\pi_b\mathcal E(P_a,P_b).
\]
Within parent \(v\), apply the same identity with normalized weights
\(w_{a\mid v}=\pi_a/\pi_v\). Multiplication by the parent mass \(\pi_v\)
gives
\[
 \sum_{a:\operatorname{pa}(a)=v}\pi_a
 \lVert\mu_{P_a}-\mu_{P_v}\rVert^2
 =\frac{1}{2\pi_v}
 \sum_{\substack{a<b\\
 \operatorname{pa}(a)=\operatorname{pa}(b)=v}}
 \pi_a\pi_b\mathcal E(P_a,P_b).
\]
Summing over \(v\) yields the expression for \(I_j\).
\end{proof}

\begin{proof}[Proof of \cref{prop:random-baseline}]
Let the centered mean embeddings be \(z_a=\mu_{P_a}-\bar\mu\), so that
\(\sum_a z_a=0\) under equal child weights. For a uniformly random subset
\(S\) of size \(s\), the standard finite-population identity is
\[
 \mathbb E\!\left[\sum_{a\in S}\lVert z_a-\bar z_S\rVert^2\right]
 =\frac{s-1}{m_j-1}\sum_{a=1}^{m_j}\lVert z_a\rVert^2.
\]
One way to verify it is to use the pairwise form
\(
\sum_{a\in S}\lVert z_a-\bar z_S\rVert^2
=s^{-1}\sum_{a<b\in S}\lVert z_a-z_b\rVert^2
\)
and the inclusion probability \(s(s-1)/[m_j(m_j-1)]\) for every pair.
For fixed parent sizes \(s_1,\ldots,s_{K_j}\), weighting each within-parent
sum by its parent probability \(s_k/m_j\) gives
\[
 \mathbb E_G[I_j(G)]
 =\frac{\sum_k(s_k-1)}{m_j-1}V_j
 =\frac{m_j-K_j}{m_j-1}V_j.
\]
Finally, \cref{prop:tree-energy} implies
\(\kappa_j(G)=1-I_j(G)/V_j\). Taking expectations yields
\(\mathbb E_G[\kappa_j(G)]=(K_j-1)/(m_j-1)\).
\end{proof}

%% file: appendices/b_secondary_analysis.tex
\section{A finite-sample consequence for distribution estimation}
\label{app:secondary-analysis}

The decomposition also determines when estimating a child distribution can benefit
from its parent. Let \(\widehat\mu_a\) be an unbiased empirical estimate of
child embedding \(\mu_a\), with positive average sampling error
\[
  T=\sum_a\pi_a
  \mathbb E\lVert\widehat\mu_a-\mu_a\rVert_{\mathcal H}^2.
\]
From independent reference data, let \(\widehat\tau_v\) and
\(\widehat\tau_0\) be unbiased estimates of parent embedding \(\mu_v\) and
root embedding \(\mu_0\). Their average estimation errors are
\[
 S_{\rm par}=\sum_a\pi_a
  \mathbb E\lVert\widehat\tau_{\operatorname{pa}(a)}
                 -\mu_{\operatorname{pa}(a)}\rVert_{\mathcal H}^2,
 \qquad
 S_{\rm root}=\mathbb E\lVert\widehat\tau_0-\mu_0\rVert_{\mathcal H}^2.
\]

\begin{proposition}[Finite-reference advantage of parent sharing]
\label{prop:oracle-sharing}
For \(\lambda\in[0,1]\), shrink each child estimate toward either its parent
or the root:
\[
 \widehat\mu^{\rm par}_a(\lambda)
 =(1-\lambda)\widehat\mu_a
   +\lambda\widehat\tau_{\operatorname{pa}(a)},
 \qquad
 \widehat\mu^{\rm root}_a(\lambda)
 =(1-\lambda)\widehat\mu_a+\lambda\widehat\tau_0.
\]
Their minimum weighted squared-error risks are
\[
 \frac{T(I_j+S_{\rm par})}{T+I_j+S_{\rm par}}
 \quad\text{and}\quad
 \frac{T(V_j+S_{\rm root})}{T+V_j+S_{\rm root}},
\]
respectively. Parent sharing has lower oracle-tuned risk exactly when
\(I_j+S_{\rm par}<V_j+S_{\rm root}\). With known targets, this reduces to
\(I_j<V_j\); either optimally weighted target also improves on the empirical
child estimate whenever its target discrepancy is finite.
\end{proposition}

Thus \(I_j\) is the structural discrepancy incurred by shrinking a child
toward its parent, whereas \(V_j\) is the corresponding discrepancy to the
root. Finite reference samples add the explicit estimation terms
\(S_{\rm par}\) and \(S_{\rm root}\).

\begin{proof}[Proof of \cref{prop:oracle-sharing}]
Consider first shrinkage toward the parent. Subtracting the true child
embedding gives
\[
 \widehat\mu^{\rm par}_a(\lambda)-\mu_a
 =(1-\lambda)(\widehat\mu_a-\mu_a)
 +\lambda(\widehat\tau_{\operatorname{pa}(a)}
               -\mu_{\operatorname{pa}(a)})
 +\lambda(\mu_{\operatorname{pa}(a)}-\mu_a).
\]
Unbiasedness and independence make the three pairwise cross terms vanish in
expectation. Summing with weights \(\pi_a\) therefore gives
\[
 R_{\rm par}(\lambda)
 =(1-\lambda)^2T+\lambda^2(I_j+S_{\rm par}).
\]
The same expansion around the root yields
\[
 R_{\rm root}(\lambda)
 =(1-\lambda)^2T+\lambda^2(V_j+S_{\rm root}).
\]
For either expression, first take the non-sampling term \(D>0\). Differentiating
\((1-\lambda)^2T+\lambda^2D\) gives the unique minimizer
\(\lambda^*=T/(T+D)\), which lies in \((0,1)\), and substitution gives the
minimum \(TD/(T+D)\). This value is strictly increasing in \(D\) because its
derivative is \(T^2/(T+D)^2>0\). Hence parent shrinkage has lower minimum risk
exactly when \(I_j+S_{\rm par}<V_j+S_{\rm root}\). Setting the reference
errors to zero gives \(I_j<V_j\). Finally, \(TD/(T+D)<T\) for finite
\(T,D>0\), so either optimally weighted target improves on the empirical child
estimate, whose risk is \(T\). If \(D=0\), the same conclusion follows at
\(\lambda=1\).
\end{proof}

%% file: appendices/c_experimental_details.tex
\section{Experimental details}
\label{app:details}

\subsection{Energy estimators and profile computation}

For empirical distributions
\(\widehat P=n^{-1}\sum_i\delta_{x_i}\) and
\(\widehat Q=m^{-1}\sum_j\delta_{y_j}\), the nonnegative estimator is
\[
\widehat{\mathcal E}_{V}(\widehat P,\widehat Q)
=\frac{2}{nm}\sum_{i,j}\|x_i-y_j\|_2
-\frac{1}{n^2}\sum_{i,i'}\|x_i-x_{i'}\|_2
-\frac{1}{m^2}\sum_{j,j'}\|y_j-y_{j'}\|_2 .
\]
This V-statistic is the energy distance between the empirical measures. The
unbiased U-statistic replaces the two within-distribution terms by
\(\{n(n-1)\}^{-1}\sum_{i\ne i'}\) and
\(\{m(m-1)\}^{-1}\sum_{j\ne j'}\). We compute both matrices from one
matrix of distances among observations. A finite-sample U-statistic may be
negative for an individual pair; we do not clip it.

For child probabilities \(\pi_a\) and parent map \(\operatorname{pa}\), the implementation
substitutes either distance matrix into
\begin{align*}
 \widehat V&=\frac12\sum_{a<b}\pi_a\pi_b\widehat{\mathcal E}_{ab},\\
 \widehat I&=\frac12\sum_v\frac{1}{\pi_v}
   \sum_{a<b:\operatorname{pa}(a)=\operatorname{pa}(b)=v}\pi_a\pi_b\widehat{\mathcal E}_{ab},\\
 \widehat F&=\widehat I/\widehat V,
 \qquad \widehat\kappa=1-\widehat F,\\
 \widehat A&=
 \frac{\widehat\kappa-(K-1)/(m-1)}
      {1-(K-1)/(m-1)},
 \qquad \widehat R=\widehat F\widehat A.
\end{align*}
At each relation, the primary design gives every child distribution equal probability.
This balancing is performed anew at every level and therefore does not induce
all internal masses from one terminal measure.

Each observation block produces one U-statistic distance matrix. We average
the matrices before computing \(\widehat V\), \(\widehat I\), their ratio, and
\(\widehat R\). For a block--child stratum \(h\), let
\(\widehat R_{h,-i}\) be the pooled score after deleting observation \(i\)
from that stratum while leaving all other strata fixed. The stratified
jackknife variance is
\[
 \widehat{\operatorname{Var}}(\widehat R)
 =\sum_h\frac{n_h-1}{n_h}
   \sum_{i=1}^{n_h}
   (\widehat R_{h,-i}-\overline R_{h,-})^2.
\]
The interval is \(\widehat R\) plus or minus 1.96 jackknife standard errors.
It describes repeated sampling of observations from the fixed child distributions, not
sampling new parents or domains. The zero point of the score is instead the
analytical average over all size-matched parent maps.

The asymptotic regime fixes the hierarchy and experimental
design while the number of independent observations from every child distribution
grows. If the distance kernel has finite second moment and \(V_j\) remains
positive, the joint U-statistic central limit theorem applies to
\((\widehat V_j,\widehat I_j)\). The delta method then gives asymptotic
normality of \(\widehat R_j\), and the stratified jackknife estimates its
first-order variance.
\rev{We report intervals for \(A_j\). Since \(A_j\) and
\(R_j=F_jA_j\) are smooth functions of \(F_j\), to first order
\(\operatorname{se}(\widehat A_j)=\operatorname{se}(\widehat R_j)/\lvert t_j-2F_j\rvert\).}

\begin{table}[H]
\centering
\scriptsize
\caption{The estimand attached to each empirical statement. Every statement
is conditional on the declared observation distribution and the design choices in the
last column.}
\label{tab:claim-estimand}
\begin{tabularx}{\textwidth}{@{}L{0.18\textwidth}Y Y Y@{}}
\toprule
Statement & Observation distribution and metric & Weighting and hierarchy & Resampled unit / held fixed\\
\midrule
Relation profile & Named child-conditional distribution; energy distance in the stated
representation & Uniform child mass; metadata or deterministic WordNet parent
map & Observation within block--child stratum / leaves, map, representation,
and metric\\
Representation sensitivity & RGB, DINOv2-L, hashed-count, Qwen3, or spike-histogram
pushforward with its stated metric & Same child weights and hierarchy within a
dataset & Observation in that pushforward / representation map and hierarchy\\
\bottomrule
\end{tabularx}
\end{table}

\subsection{Matched interval calibration}
\label{sec:interval-calibration}

\rev{We calibrated the reported interval for \(A\) using one-dimensional,
equal-variance Gaussian child distributions. Five designs reproduce the child count,
parent count, parent-size vector, block count, and observations per child of
the finest Aircraft, SHD, ImageNet-R, Amazon Reviews, and ImageNet-1k
relations. In each design, fixed child means place the population value of
\(A\) exactly at zero, the random-parent boundary. Over 200 samples per
design, coverage is 94.0--97.5\%, with one-sided false-positive rates of
0.5--3.5\%.

A second setting keeps \(A=0\) but contracts the between-distribution variation toward
zero. The interval is then conservative (coverage 99.5--100\%, false-positive
rate 0--0.5\%), but up to 12.5\% of samples yield a nonpositive estimate of
\(V\), for which the ratio is undefined. This stress test locates the
regularity limit of the procedure. The reported interval approximates
observation sampling for fixed distributions with positive variation; it is not
uniformly valid at \(V=0\). The criterion of \cref{def:mcr} does not rely on
the interval: it is a permutation test.}

\subsection{Observation blocks and transformations}

FGVC-Aircraft is divided into five blocks of 20 observations per variant, SHD
into three blocks of 6 observations per speaker--word distribution, and ImageNet-R into
three blocks of 16 observations per class. CIFAR-100 and Amazon Reviews use
five blocks of 48 observations per terminal distribution; ImageNet-1k uses two blocks
of 24. \rev{HD audio uses one block of 9 recordings per speaker--digit distribution (the smallest distribution has 19), and Capture-24 two blocks of 24 windows per participant--activity distribution, over the 883 distributions with at least 96 windows; the atypicality statistics use a further disjoint draw of the same size.} Every selected observation enters the complete-distribution profile. Only the
cross-fitted sensitivities and downstream experiments assign training,
validation, or test roles.

For the ImageNet-R partition sensitivity, split seeds 20260805--20260816 use
the same three-block design and per-leaf allocation as the primary seed
20260804. A second calculation partitions the same 48 observations per class
into two, three, four, or six blocks.

\subsection{Representations and hierarchy construction}

The learned representations are identified by the following versions:
\begin{center}
\small
\begin{tabular}{ll}
DINOv2-L & \texttt{47b73eefe95e8d44ec3623f8890bd894b6ea2d6c}\\
Qwen3-Embedding-4B & \texttt{5cf2132abc99cad020ac570b19d031efec650f2b}\\
\rev{HuBERT-base} & \rev{\texttt{dba3bb02fda4248b6e082697eee756de8fe8aa8a}}\\
\rev{harnet10 (ssl-wearables)} & \rev{\texttt{150550ea5d41800229c95e36f88f5bf0d2e7cf04}}.
\end{tabular}
\end{center}
DINOv2 contributes its 1024-dimensional class token. Qwen3-Embedding-4B
contributes the final non-padding token from review text truncated to 512
tokens, without a task prompt. Both features are normalized and used in full
in the primary analysis. RGB observations are deterministic 32-by-32 bilinear
resizes in \([0,1]\). \rev{The CIFAR-100 pixel representation averages the
luminance (\(0.299R+0.587G+0.114B\)) of the 32-by-32 image over 4-by-4 blocks,
giving 8-by-8 block means.}

Because DINOv2 was pretrained on a large curated image collection, its profile
may express object-semantic regularities learned during pretraining as well as
structure in the target observations \citep{oquab2024dinov2}. The RGB rows
measure distinct pushforward distributions; they do not make the DINO result
representation-free.

In ImageNet-1k and ImageNet-R, every class identifier is a WordNet noun synset.
When several hypernym paths exist, we choose the longest and resolve ties
lexicographically. Ancestors four and two edges above each leaf define the
coarse and middle levels. This deterministic two-edge spacing creates two
successive relations without asserting a uniquely preferred semantic depth.

For ImageNet-1k, we use all 1,000 classes in the released validation split
\citep{deng2009imagenet}. Each class contains 50 images. Before reading image
contents, we retain the 48 files with the smallest stable hashes of their
official validation filenames. The resulting 48,000-image construction has
118 coarse and 308 middle nodes.

Amazon Reviews 2023 supplies product-category paths and review text
\citep{hou2026amazon}. Within Electronics, we take category prefixes at depths
two, three, and four after removing the common root. Terminal categories must
contain at least 1,000 products and participate in both non-singleton
relations. Stable hashing selects one review from each of 240 distinct
products per terminal category. This yields 27,120 reviews in 113 terminal,
30 middle, and 8 coarse categories. The Qwen representation is paired with a
fixed 64-bin hashed-count representation of the same texts
\citep{zhang2025qwen3embedding}\rev{: each word is assigned by a fixed hash
function to one of 64 bins, and a review is represented by its log word
count per bin, normalized to unit length.}

\rev{DBpedia uses the released three-level ontology labels of Wikipedia
abstracts \citep{lehmann2015dbpedia} (Hugging Face
\texttt{DeveloperOats/DBPedia\_Classes}, revision \texttt{4d0aa96}; 337{,}739
abstracts in 9, 70, and 219 classes, at least 181 per class). We retain the
150 abstracts with the smallest stable hashes of their text in each class,
32{,}850 abstracts in all, and represent them exactly as the Amazon reviews:
64-bin hashed counts and the Qwen3-Embedding-4B output. Profiles and tests use
the ImageNet-1k block design.}

For ImageNet-R, the resulting hierarchy has 56 coarse nodes, 113 middle nodes,
and 200 classes. We repeat the DINO analysis under twelve split seeds and under
two, four, and six blocks while holding the budget at 48 observations per
class.

FGVC-Aircraft uses the released manufacturer, family, and variant text files.
Code checks verify that each variant maps to exactly one family and one
manufacturer. SHD terminal identifiers combine the released speaker identity
with the word, making the nesting exact. Events are binned into 32 time bins
and 35 contiguous cochlear-channel bins. The untransformed relative-frequency
distribution tests sensitivity to the square-root transform used by the primary distribution,
whose Euclidean distance equals the Hellinger distance up to a constant.
\rev{HD audio uses the raw recordings at 16\,kHz; the representation is the
time-averaged output of HuBERT-base, normalized. Capture-24 windows are 10
seconds at 30\,Hz; the leaf distributions are the 883 participant--activity cells with
at least 96 windows, and the representation is the normalized harnet10
output. In both, block designs follow \cref{app:details}.}

\begin{table}[H]
\centering
\footnotesize
\caption{Provenance of the input data. SHA-256 prefixes identify the local
archives; the reproducibility record contains the complete hashes.}
\label{tab:data-provenance}
\begin{tabularx}{\textwidth}{@{}L{0.20\textwidth}Y L{0.28\textwidth}@{}}
\toprule
Dataset & Source artifact & SHA-256 prefix\\
\midrule
ImageNet-1k validation & Official \texttt{ILSVRC2012\_img\_val.tar}
& \texttt{c7e06a6c0bac\ldots}\\
ImageNet-1k devkit & Official \texttt{ILSVRC2012\_devkit\_t12.tar.gz}
& \texttt{b59243268c0d\ldots}\\
Amazon Reviews Electronics & Official \texttt{Electronics.jsonl.gz}
& \texttt{17b2c5f3736d\ldots}\\
FGVC-Aircraft 2013b & Official \texttt{fgvc-aircraft-2013b.tar.gz}
& \texttt{e4e323d410e2\ldots}\\
ImageNet-R & Official \texttt{imagenet-r.tar}
& \texttt{18c6bf493b39\ldots}\\
SHD train & Official \texttt{shd\_train.h5}
& \texttt{2bddb4bd4673\ldots}\\
SHD test & Official \texttt{shd\_test.h5}
& \texttt{47d8621a092c\ldots}\\
\bottomrule
\end{tabularx}
\end{table}

\subsection{Compute and public artifacts}

Feature extraction used one CUDA GPU; the energy profiles ran on
CPU. The public project includes every blockwise and aggregate model-free row,
ImageNet-R partition sensitivity, source hashes,
the analysis configuration,
and the scripts used to regenerate every figure. Unit tests cover the energy
estimators, weighted identities, degenerate boundaries, observation
jackknife, randomization, cross-fitted centering, parent maps, hierarchy
parsing, split disjointness, and structured-innovation
identities.

The accompanying provenance record gives source URLs, complete archive hashes,
and usage terms. ImageNet and Aircraft images are offered for non-commercial
research, SHD is licensed under CC BY 4.0, and rights to ImageNet-R images
remain with their upstream sources. We redistribute neither raw observations
nor learned features for individual observations. All quantitative paper
figures rebuild from checksum-protected aggregate tables; the hierarchy
illustration is generated from the licensed source data. The project code is
MIT-licensed.

%% file: appendices/d_supplementary_results.tex
\section{Supplementary results}
\label{app:supplement}

\subsection{Representation profiles}

\begin{table}[H]
\centering
\scriptsize
\caption{Profiles for the paired representations. Each row is a distinct
pushforward distribution; columns: variation \(V\), innovation fraction \(F\), and adjusted parent organization \(A\) with its approximate 95\% observation-jackknife interval.}
\label{tab:representation-sensitivity}
\begin{tabularx}{\textwidth}{@{}Y L{0.19\textwidth}rrrr@{}}
\toprule
Distribution & Child / parent & \(V\) & \(F\) & \(A\) & 95\% CI of \(A\)\\
\midrule
Aircraft DINO & family / maker
& .214 & .335 & .421 & [.414,.429]\\
Aircraft DINO & variant / family
& .193 & .0074 & .976 & [.964,.987]\\
SHD frequencies & word / language
& .0073 & .983 & -.037 & [$-$.040,$-$.035]\\
SHD frequencies & speaker / word
& .023 & .667 & .275 & [.269,.282]\\
ImageNet-R RGB & middle / coarse
& .258 & .414 & .186 & [$-$.011,.383]\\
ImageNet-R RGB & class / middle
& .278 & .262 & .402 & [.224,.580]\\
\bottomrule
\end{tabularx}
\end{table}

\subsection{ImageNet-R partition sensitivity}

The finding is insensitive to the computational partition. Across twelve
split seeds, \(A\) ranges from 0.108 to 0.124 at the middle/coarse relation
and from 0.152 to 0.172 at the class/middle relation, and every 95\% interval
excludes zero. Dividing the same 48 images per class into two, three, four,
or six blocks yields the narrower ranges 0.120--0.123 and 0.159--0.160.

\subsection{Cross-fitted location sensitivity}

Cross-fitted location removal measures how much organization remains beyond
the child means. We estimate each child mean from a disjoint reference sample
\(R_a\), score \(x_i-|R_a|^{-1}\sum_{r\in R_a}x_r\) instead of \(x_i\), and
recompute the size-matched pair-dispersion statistic. Centering changes the
conditional distributions, so this is a sensitivity analysis, not the primary
endpoint. Parent organization remains detectable in both CIFAR
representations, at the fine ImageNet-1k relation, and at the coarse Amazon
relation in both representations (\cref{tab:centered-crossfit}).

\begin{table}[H]
\centering
\footnotesize
\caption{Relative energy advantage of the declared parent after subtracting
child means estimated from disjoint reference observations. These descriptive
values use the size-matched pair-dispersion statistic rather than the primary
complete-distribution profile.}
\label{tab:centered-crossfit}
\begin{tabularx}{\textwidth}{@{}Y L{0.22\textwidth}r@{}}
\toprule
Distribution & Child / parent & advantage [95\% interval]\\
\midrule
CIFAR-100 pixels & class / superclass & 2.54 [0.64,4.45]\%\\
CIFAR-100 DINOv2-L & class / superclass & 1.54 [1.22,1.86]\%\\
ImageNet-1k DINOv2-L & middle / coarse & 7.27 [-0.72,15.27]\%\\
ImageNet-1k DINOv2-L & class / middle & 3.37 [1.81,4.93]\%\\
Amazon counts & middle / coarse & 9.78 [6.95,12.61]\%\\
Amazon counts & category / middle & 0.41 [-1.86,2.69]\%\\
Amazon Qwen3-4B & middle / coarse & 9.89 [8.51,11.27]\%\\
Amazon Qwen3-4B & category / middle & -0.45 [-1.82,0.92]\%\\
\bottomrule
\end{tabularx}
\end{table}

%% file: appendices/e_rebuttal_analyses.tex
\section{\ifapps Atypicality, representation controls, depth, and learner analyses\else Atypicality, representation controls, and depth\fi}
\label{app:rebuttal}

\rev{All analyses in this appendix use one
leaf-balanced draw per dataset with the per-leaf budgets of
\cref{app:details}, drawn independently of the main analysis. ImageNet-1k
uses a resized copy of the same official validation split; Amazon Reviews
reuses the main sample exactly. The profile values on these draws reproduce
those of \cref{tab:main-results} closely, for example ImageNet-1k DINOv2-L
\((F,A)=(0.565,0.087)\) and \((0.605,0.126)\) against \((0.566,0.086)\) and
\((0.606,0.124)\).}

\subsection{Atypicality statistics for every reported relation}
\label{app:stronger}

\begin{table}[H]
\centering
\scriptsize
\caption{\rev{Randomization statistics for every relation reported in the
paper, including the representation-sensitivity rows. \(z\) and percentile
refer to \(A\) among 2{,}000 size-matched random parent maps. ``Acc.'' is the
nearest-parent accuracy of \cref{sec:randomization}, followed by its mean and
95th percentile under random maps and the percentile of the supplied map. Pass
counts on \(A\) are identical at the 95th, 99th, and 99.82th percentile
(Bonferroni at family-wise level 0.05 over the 28 rows).}}
\label{tab:stronger}
\begin{tabular}{@{}llcrrrrr@{}}
\toprule
Distribution & Child / parent & role & \(z(A)\) & pct.\ \(A\) & acc. & null mean / q95 & pct.\ acc.\\
\midrule
CIFAR-100 pixels & class / superclass & main & 9.6 & 100.0 & 0.29 & 0.05 / 0.10 & 100.0\\
CIFAR-100 DINOv2-L & class / superclass & main & 35.3 & 100.0 & 0.65 & 0.03 / 0.06 & 100.0\\
ImageNet-1k DINOv2-L & middle / coarse & main & 3.9 & 100.0 & 0.14 & 0.07 / 0.10 & 100.0\\
ImageNet-1k DINOv2-L & class / middle & main & 16.9 & 100.0 & 0.39 & 0.02 / 0.03 & 100.0\\
Amazon counts & middle / coarse & main & 1.4 & 92.0 & 0.43 & 0.13 / 0.27 & 100.0\\
Amazon counts & category / middle & main & 9.1 & 100.0 & 0.24 & 0.03 / 0.06 & 100.0\\
Amazon Qwen3-4B & middle / coarse & main & 7.8 & 100.0 & 0.77 & 0.15 / 0.27 & 100.0\\
Amazon Qwen3-4B & category / middle & main & 24.6 & 100.0 & 0.59 & 0.04 / 0.07 & 100.0\\
Aircraft RGB & family / maker & main & 5.1 & 100.0 & 0.18 & 0.03 / 0.07 & 100.0\\
Aircraft RGB & variant / family & main & 4.5 & 100.0 & 0.11 & 0.01 / 0.04 & 99.9\\
SHD Hellinger & word / language & main & $-$1.1 & 4.0 & 0.20 & 0.49 / 0.70 & 3.5\\
SHD Hellinger & speaker / word & main & 37.2 & 100.0 & 0.37 & 0.05 / 0.08 & 100.0\\
ImageNet-R DINOv2-L & middle / coarse & main & 3.1 & 100.0 & 0.18 & 0.04 / 0.09 & 100.0\\
ImageNet-R DINOv2-L & class / middle & main & 6.4 & 100.0 & 0.46 & 0.03 / 0.07 & 100.0\\
Aircraft DINOv2-L & family / maker & sens. & 8.4 & 100.0 & 0.27 & 0.02 / 0.07 & 100.0\\
Aircraft DINOv2-L & variant / family & sens. & 11.7 & 100.0 & 0.67 & 0.01 / 0.04 & 100.0\\
SHD frequencies & word / language & sens. & $-$1.1 & 3.6 & 0.25 & 0.48 / 0.70 & 6.0\\
SHD frequencies & speaker / word & sens. & 36.6 & 100.0 & 0.38 & 0.05 / 0.08 & 100.0\\
ImageNet-R RGB & middle / coarse & sens. & 0.9 & 82.0 & 0.01 & 0.01 / 0.04 & 49.0\\
ImageNet-R RGB & class / middle & sens. & 3.7 & 100.0 & 0.01 & 0.00 / 0.02 & 67.5\\
\rev{HD audio HuBERT} & \rev{digit / language} & \rev{main} & \rev{$-$0.3} & \rev{42.4} & \rev{0.40} & \rev{0.48 / 0.70} & \rev{23.4}\\
\rev{HD audio HuBERT} & \rev{speaker / digit} & \rev{main} & \rev{106.5} & \rev{100.0} & \rev{0.96} & \rev{0.05 / 0.08} & \rev{100.0}\\
\rev{Capture-24 harnet10} & \rev{cell / participant} & \rev{main} & \rev{$-$8.2} & \rev{0.0} & \rev{0.00} & \rev{0.01 / 0.01} & \rev{4.5}\\
\rev{Capture-24 harnet10} & \rev{cell / activity} & \rev{main} & \rev{274.6} & \rev{100.0} & \rev{0.74} & \rev{0.07 / 0.12} & \rev{100.0}\\
\rev{DBpedia counts} & \rev{middle / coarse} & \rev{main} & \rev{8.1} & \rev{100.0} & \rev{0.76} & \rev{0.23 / 0.34} & \rev{100.0}\\
\rev{DBpedia counts} & \rev{class / middle} & \rev{main} & \rev{12.8} & \rev{100.0} & \rev{0.45} & \rev{0.02 / 0.05} & \rev{100.0}\\
\rev{DBpedia Qwen3-4B} & \rev{middle / coarse} & \rev{main} & \rev{11.3} & \rev{100.0} & \rev{0.81} & \rev{0.25 / 0.36} & \rev{100.0}\\
\rev{DBpedia Qwen3-4B} & \rev{class / middle} & \rev{main} & \rev{31.9} & \rev{100.0} & \rev{0.66} & \rev{0.03 / 0.06} & \rev{100.0}\\
\bottomrule
\end{tabular}
\end{table}

\subsection{Representation controls}
\label{app:controls}

\begin{figure}[H]
  \centering
  \includegraphics[width=\textwidth]{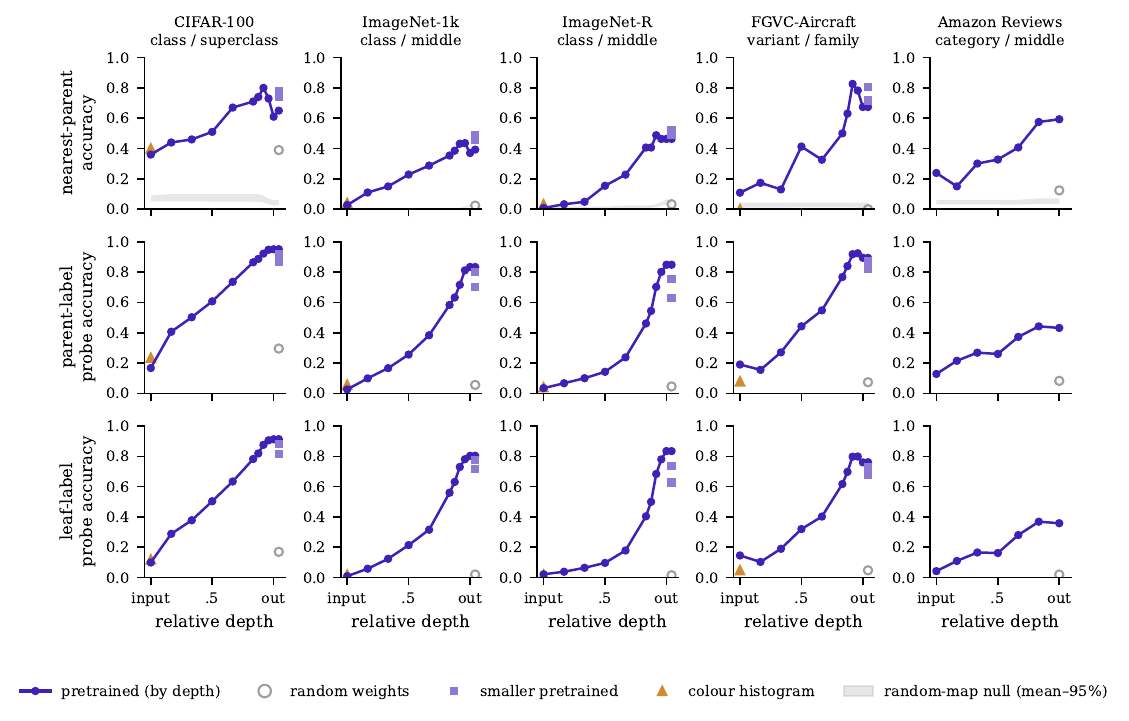}
  \caption{\rev{\textbf{Organization across depth.} Top: nearest-parent
  accuracy of the finest relation with the random-map null (mean to 95th
  percentile). Middle and bottom: held-out linear-probe accuracy for the
  parent and the leaf label. Input level at depth 0; pretrained blocks at
  block/total depth; output (after the final layer norm) at the right end.
  Open circles: random weights; squares: smaller pretrained models;
  triangles: colour histogram.}}
  \label{fig:depth}
\end{figure}

\begin{figure}[H]
  \centering
  \includegraphics[width=0.8\textwidth]{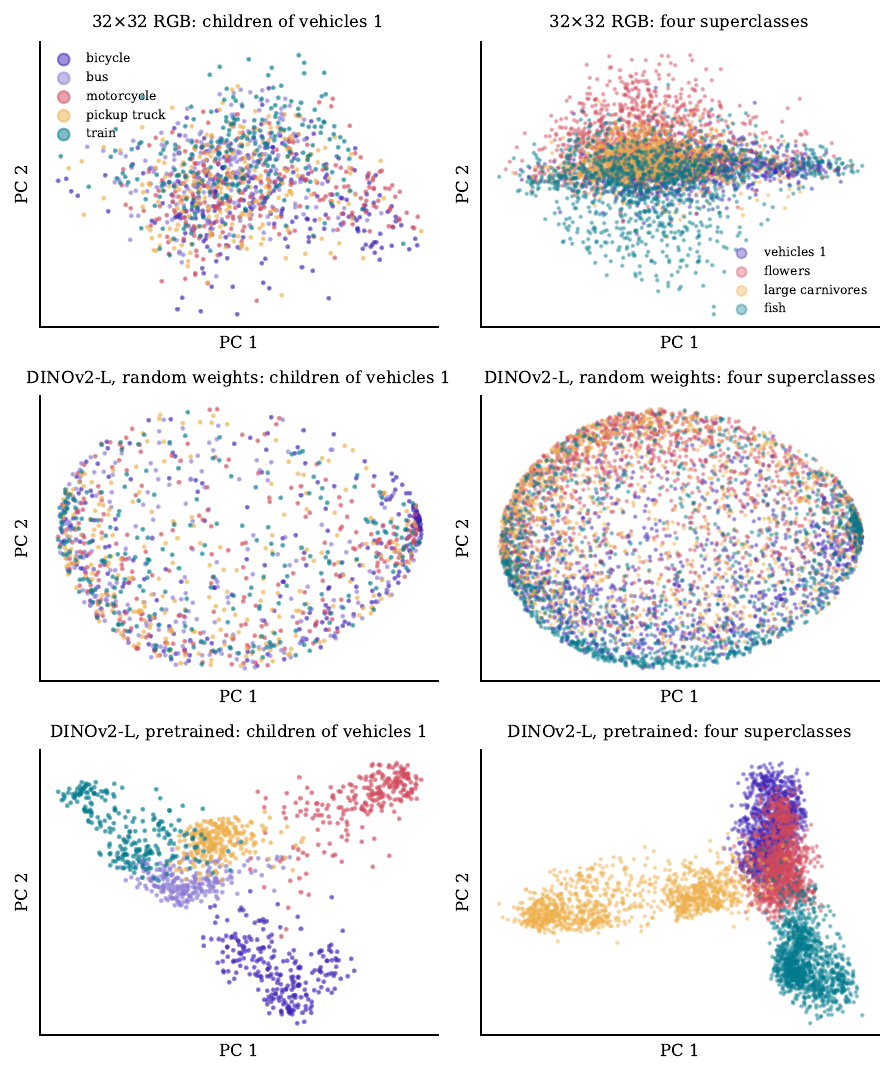}
  \caption{\rev{\textbf{PCA projections of CIFAR-100.} Left: the five classes of
  one superclass (PCA fitted within the superclass). Right: four superclasses.
  Rows: raw RGB, random-weight DINOv2-L, pretrained DINOv2-L. Two-dimensional
  projections understate structure that the full-dimensional distances
  capture.}}
  \label{fig:projection}
\end{figure}

\rev{For CIFAR-100, ImageNet-1k, ImageNet-R, and FGVC-Aircraft we extract
32\(\times\)32 RGB, a 64-bin joint colour histogram of that image (square
root, so that Euclidean distance is Hellinger distance up to a constant), the
DINOv2-L class token after every block from 20 to 24 and after blocks 4, 8,
12, and 16, the DINOv2-L output after the final layer norm, a DINOv2-L with
random weights, and the outputs of DINOv2-S and DINOv2-B. For Amazon Reviews
we extract the 64-bin hashed counts, the Qwen3-Embedding-4B final-token
feature after blocks 6 to 30 and at the output, and a randomly initialized
Qwen3 of the same architecture. All features are \(\ell_2\)-normalized.
Linear probes for the parent and the leaf label are trained on one third of
each class and tested on another.
\Cref{fig:depth} summarizes the finest relation of every dataset,
\cref{tab:cifar-controls} lists the full CIFAR-100 profile, and
\cref{tab:depth-controls} every image relation.

Four results bear on the source of the measured organization.
(i)~The randomization criterion registers organization of any origin. The
colour histogram passes it on CIFAR-100 and on both ImageNet-1k relations,
with \(z(A)\) above raw RGB, so the raw-input organization is largely colour
statistics. The strength of the organization separates it from that of
pretrained features: at DINOv2-L block 20, \(z(A)\) exceeds the colour, RGB,
and random-weight values in all seven relations, and at the output in five
(\cref{tab:depth-controls}). Nearest-parent accuracy agrees (ImageNet-1k
class/middle: 0.04 against 0.39).
(ii)~Random weights are not a neutral baseline: architecture alone fixes which
input statistics a random network preserves \citep{saxe2011random}. The
random-weight DINOv2-L is invariant to the order of its input patches:
permuting the 16\(\times\)16 grid of patches leaves its class-distribution distances
unchanged (Spearman 1.000 in all seven relations), so it computes a pooled
statistic of local patches. Its class-distribution geometry is closer to the colour
histogram's than raw RGB is (Spearman 0.89 against 0.76 on CIFAR-100).
(iii)~The fall of \(A\) at the output happens inside blocks 21 to 24, not in
the final layer norm (\cref{tab:cifar-controls}), on CIFAR-100, ImageNet-1k,
and ImageNet-R. Over these blocks both probes keep rising (CIFAR-100 leaf
probe 0.78 to 0.91, parent probe 0.86 to 0.95): the last blocks separate
sibling classes while both levels remain linearly decodable, which raises
\(F\) and lowers \(A\). \rev{At the output, \(z(A)\) still exceeds the
raw-input, colour, and random-weight values in five of the seven relations;
the exceptions are the two ImageNet-1k relations.} This fall of \(A\) occurs in every model we
measured; a loss of agreement with WordNet occurs only in DINOv2-L
(\cref{app:finetune}). For Aircraft variants, \(A\) rises over the same blocks.
(iv)~Similarity of the class-distribution geometry to the colour histogram's falls with
depth (CIFAR-100 Spearman 0.94 at block 4, 0.51 at block 20, 0.22 at the
output).
Random projections of the DINOv2-L features to 16 to 512 dimensions leave
\(F\) and \(A\) unchanged within seed variation (CIFAR-100 \(A\) .165--.187
against .172), and TwoNN intrinsic-dimension estimates (8--26) show no
monotone relation to the profile. \Cref{fig:projection} shows two-dimensional
projections.}

\begin{table}[H]
\centering
\scriptsize
\caption{\rev{CIFAR-100 class/superclass profile across representations of the
same images, with held-out parent- and leaf-label probe accuracy. Blocks 21
to 24 raise \(F\) and lower \(A\) while both probes rise.}}
\label{tab:cifar-controls}
\begin{tabular}{@{}lrrrrrr@{}}
\toprule
Representation & \(F\) & \(A\) & \(z(A)\) & acc. & parent probe & leaf probe\\
\midrule
Colour histogram (64 bins) & 0.461 & 0.430 & 15.8 & 0.40 & 0.23 & 0.12\\
32$\times$32 RGB & 0.485 & 0.400 & 12.8 & 0.36 & 0.17 & 0.10\\
DINOv2-L, random weights & 0.477 & 0.409 & 11.4 & 0.39 & 0.30 & 0.17\\
DINOv2-L, block 4 & 0.438 & 0.458 & 13.9 & 0.44 & 0.41 & 0.29\\
DINOv2-L, block 8 & 0.432 & 0.465 & 16.5 & 0.46 & 0.50 & 0.38\\
DINOv2-L, block 12 & 0.415 & 0.486 & 22.6 & 0.51 & 0.61 & 0.50\\
DINOv2-L, block 16 & 0.329 & 0.593 & 27.2 & 0.67 & 0.74 & 0.63\\
DINOv2-L, block 20 & 0.315 & 0.610 & 29.7 & 0.71 & 0.86 & 0.78\\
DINOv2-L, block 21 & 0.333 & 0.587 & 30.8 & 0.74 & 0.89 & 0.82\\
DINOv2-L, block 22 & 0.428 & 0.470 & 32.0 & 0.80 & 0.92 & 0.88\\
DINOv2-L, block 23 & 0.615 & 0.239 & 30.0 & 0.73 & 0.95 & 0.91\\
DINOv2-L, block 24 (before LN) & 0.683 & 0.155 & 31.1 & 0.61 & 0.95 & 0.91\\
DINOv2-L, output & 0.669 & 0.172 & 35.3 & 0.65 & 0.95 & 0.91\\
DINOv2-S, output & 0.530 & 0.344 & 35.8 & 0.74 & 0.87 & 0.82\\
DINOv2-B, output & 0.601 & 0.257 & 36.8 & 0.78 & 0.92 & 0.88\\
\bottomrule
\end{tabular}
\end{table}

\begin{table}[H]
\centering
\scriptsize
\caption{\rev{Every image relation in the colour histogram (col), 32$\times$32
RGB (in), random-weight DINOv2-L (rnd), DINOv2-L block 20 (b20), and the
DINOv2-L output (out). The test registers colour-level organization; at
block 20, \(z(A)\) exceeds the colour, RGB, and random-weight values in every
relation, and the secondary nearest-parent accuracy agrees.}}
\label{tab:depth-controls}
\setlength{\tabcolsep}{2.2pt}
\begin{tabular}{@{}ll rrrrr rrrrr rrrrr@{}}
\toprule
& & \multicolumn{5}{c}{\(A\)} & \multicolumn{5}{c}{\(z(A)\)} & \multicolumn{5}{c}{nearest-parent acc.}\\
\cmidrule(lr){3-7}\cmidrule(lr){8-12}\cmidrule(l){13-17}
Data & Child / parent & col & in & rnd & b20 & out & col & in & rnd & b20 & out & col & in & rnd & b20 & out\\
\midrule
CIFAR-100 & class / superclass & 0.43 & 0.40 & 0.41 & 0.61 & 0.17 & 15.8 & 12.8 & 11.4 & 29.7 & 35.3 & 0.40 & 0.36 & 0.39 & 0.71 & 0.65\\
ImageNet-1k & middle / coarse & 0.40 & 0.25 & 0.35 & 0.42 & 0.09 & 9.6 & 4.8 & 7.6 & 22.5 & 3.9 & 0.07 & 0.06 & 0.04 & 0.13 & 0.14\\
ImageNet-1k & class / middle & 0.49 & 0.40 & 0.48 & 0.60 & 0.13 & 28.9 & 18.9 & 23.6 & 80.1 & 16.9 & 0.04 & 0.03 & 0.02 & 0.35 & 0.39\\
ImageNet-R & middle / coarse & 0.25 & 0.14 & 0.22 & 0.38 & 0.11 & 2.4 & 0.9 & 1.8 & 7.7 & 3.1 & 0.00 & 0.01 & 0.01 & 0.15 & 0.18\\
ImageNet-R & class / middle & 0.38 & 0.42 & 0.33 & 0.61 & 0.16 & 4.4 & 3.7 & 3.4 & 13.4 & 6.4 & 0.03 & 0.01 & 0.03 & 0.41 & 0.46\\
Aircraft & family / maker & 0.54 & 0.57 & 0.63 & 0.51 & 0.42 & 5.0 & 5.1 & 4.8 & 6.4 & 8.4 & 0.07 & 0.18 & 0.11 & 0.25 & 0.27\\
Aircraft & variant / family & 0.81 & 0.89 & 0.87 & 0.87 & 0.97 & 4.2 & 4.5 & 3.7 & 6.4 & 11.7 & 0.00 & 0.11 & 0.00 & 0.50 & 0.67\\
\bottomrule
\end{tabular}
\end{table}

\subsection{Selecting a hierarchy on the evaluation data}
\label{app:selection}

\rev{We split every class's observations into halves. On the first half, a
parent map with the supplied group sizes is optimized to maximize \(A\) by
steepest-descent swaps from five random starts and, separately, from the
supplied map. Both the optimized and the supplied maps are scored on both
halves with the randomization \(z\) (2{,}000 random maps of the same matrix;
for pseudo-classes, where the estimated \(V\) can be negative, \(z\) is
computed for \(-I\), which equals \(z(A)\) whenever \(V>0\)) and with
nearest-parent accuracy. Pseudo-classes reassign the observations of the
dataset to classes at random, so all class distributions are equal and any
organization is noise. ARI is the adjusted Rand index between the optimized
and supplied maps.}

\begin{table}[H]
\centering
\scriptsize
\caption{\rev{Selection inflation. In-sample: half used for the
optimization; held-out: the other half. Without real structure, the selected
map reaches \(z=19\) and \(75\) in sample and falls to chance on held-out data.
With real structure, the selected map transfers.}}
\label{tab:selection}
\setlength{\tabcolsep}{3.5pt}
\begin{tabular}{@{}ll rr rr rr r@{}}
\toprule
& & \multicolumn{2}{c}{supplied \(z\)} & \multicolumn{2}{c}{optimized \(z\)} & \multicolumn{2}{c}{optimized acc.} & \\
\cmidrule(lr){3-4}\cmidrule(lr){5-6}\cmidrule(lr){7-8}
Data & Representation & in & out & in & out & in & out & ARI\\
\midrule
CIFAR-100 class / superclass & RGB & 12.5 & 12.7 & 22.1 & 20.7 & 0.78 & 0.64 & 0.18\\
& DINOv2-L & 35.7 & 35.6 & 36.6 & 36.3 & 0.70 & 0.69 & 0.55\\
& DINOv2-L, pseudo-classes & 0.2 & 0.8 & 19.1 & 1.7 & 0.92 & 0.11 & \(-0.01\)\\
ImageNet-1k class / middle & RGB & 16.6 & 18.2 & 46.5 & 31.6 & 0.53 & 0.03 & 0.02\\
& DINOv2-L & 17.0 & 16.6 & 50.6 & 48.4 & 0.64 & 0.61 & 0.11\\
& DINOv2-L, pseudo-classes & \(-0.4\) & \(-1.6\) & 75.1 & 1.3 & 0.20 & 0.00 & 0.00\\
\bottomrule
\end{tabular}
\end{table}

\rev{Three observations follow. First, a randomization test on the selection
data cannot evaluate a selected hierarchy: on pseudo-classes it reports
\(z=75\) for pure noise, above every supplied image and text relation
in \cref{tab:main-results}, and the inflation is largest at the finest relation,
where each class has only 24 observations per half. Second, held-out profiles
do evaluate selected hierarchies: on real data the selected maps keep most of
their organization out of sample. Third, the best-organized hierarchy depends
on the representation. In RGB it is unrelated to the supplied hierarchy
(ARI 0.18 and 0.02) and organized far better (CIFAR-100 held-out \(A\) 0.68
against 0.41), so the raw-input organization of the supplied hierarchy is a
weak projection of colour-level structure (\cref{app:controls}). In DINOv2-L,
CIFAR-100 superclasses are close to the best map found (ARI 0.55; held-out
\(A\) 0.172 against 0.179), whereas on ImageNet-1k a selected map is organized
much better than the WordNet middle level (held-out \(z\) 48 against 17).}

\subsection{Depth, a late-block loss of hierarchical agreement in DINOv2-L, and its repair}
\label{app:finetune}

\rev{\paragraph{Organization across depth.} In every pretrained image model
we measured on ImageNet-1k, agreement of the representation with the WordNet
hierarchy grows with depth (\cref{app:controls}, \cref{fig:depth}). \(A\)
itself peaks in intermediate blocks and then falls in every model, because
the last blocks separate sibling classes and \(F\) rises (class/middle peak and
output: MoCo v3-B .59 at block 6 and .32; I-JEPA-H .55 at block 12 and .30;
CLIP-B .64 at block 10 and .54; SigLIP\,2-B .61 at block 6 and .46; DINOv2-L
.62 at block 16 and .13). This is the expected behaviour of a variance share,
not a loss of hierarchy. \Cref{tab:depth-agreement} measures agreement
directly: the share of held-out images placed in their own WordNet middle
node by the hierarchy extracted from the features (energy agglomerative
clustering, cut to the size of the WordNet level), the cophenetic correlation
of that tree with WordNet \citep{zeng2023structured}, and the nearest-parent
accuracy at class/middle. Placement and accuracy rise up to the output in
every model except DINOv2-L, whose last blocks lose agreement: placement
falls from .329 at block 23 to .294 at the output, and accuracy from .436 to
.393. MAE-B shows no semantic hierarchy at any depth (placement .06--.08).

\begin{table}[H]
\centering
\scriptsize
\caption{\rev{Agreement with the WordNet hierarchy across depth on the
ImageNet-1k sample: maximum over blocks (block) and value at the output.}}
\label{tab:depth-agreement}
\begin{tabular}{@{}lrrrr@{}}
\toprule
Model & placement, max (block) & placement, output & cophenetic, max (block) & cophenetic, output\\
\midrule
DINOv2-L & .329 (23) & .294 & .209 (21--22) & .178\\
MoCo v3-B & .275 (12) & .275 & .169 (11) & .154\\
I-JEPA-H & .266 (32) & .266 & .142 (31) & .135\\
CLIP-B & .299 (12) & .299 & .215 (12) & .215\\
SigLIP\,2-B & .350 (12) & .350 & .232 (11) & .221\\
MAE-B & .075 (10) & .070 & .006 (11--12) & .006\\
\bottomrule
\end{tabular}
\end{table}

\paragraph{A label-free repair.} We fine-tune the last blocks of DINOv2-L with an
objective built from the energy distance and the hierarchy of distributions of
\cref{sec:framework}. For a point \(x\) and a distribution \(P_k\), the energy distance
between the point mass and the distribution is
\(\mathcal E(\delta_x,P_k)=2\,\mathbb E\lVert x-Y\rVert-\mathbb E\lVert Y-Y'\rVert\),
\(Y,Y'\sim P_k\); averaged over \(x\sim P_c\) it equals
\(\mathcal E(P_c,P_k)\) plus the constant \(\mathbb E\lVert X-X'\rVert\), so it
is the point-level form of the distribution distances from which the profile is
computed. The objective is the smooth nearest-distribution rule, a softmax over
\(-\mathcal E(\delta_x,P_k)/0.1\): at the finer level over the distributions of the
point's siblings, which rewards new variation within the parent, and at the
coarser level over all parent distributions (weight 2), which rewards organization by
the parent. No labels enter. The distributions are
those of a hierarchy extracted from the model's own features: energy
agglomerative clustering \citep{szekely2005hierarchical} of 30{,}000 points,
cut at 1{,}000 and 118 clusters (the sizes of the WordNet levels; this is the
only information about the supplied hierarchy that is used), with every point
assigned to the distribution nearest in energy distance. The hierarchy is extracted
first from block 20 and then, at every epoch, from an exponential moving
average of the fine-tuned model. We fine-tune blocks 21--24 and the final
layer norm for four epochs (AdamW, learning rate \(10^{-5}\), batch 128) on
the 64{,}000 unlabeled ImageNet-1k training images of the pool, and evaluate
on the held-out images of \cref{sec:results}. The control (\emph{flat}) uses
the finer-level term alone.

Agreement with WordNet is measured as in \cref{tab:depth-agreement}.
\Cref{tab:finetune} lists the results (three seeds; standard deviations are at
most 0.023).

\begin{table}[H]
\centering
\scriptsize
\caption{\rev{Label-free fine-tuning of DINOv2-L blocks 21--24 on unlabeled
ImageNet-1k images; mean over three seeds. CIFAR-100 and Aircraft are not seen
during fine-tuning.}}
\label{tab:finetune}
\begin{tabular}{@{}lrrr@{}}
\toprule
& checkpoint & flat & hierarchical\\
\midrule
ImageNet-1k \(A\), class / middle & .126 & .195 & .276\\
ImageNet-1k \(A\), middle / coarse & .087 & .125 & .178\\
ImageNet-1k images in own WordNet middle node & .294 & .327 & .346\\
ImageNet-1k images in own WordNet coarse node & .237 & .247 & .247\\
ImageNet-1k cophenetic correlation & .178 & .218 & .223\\
CIFAR-100 \(A\), class / superclass & .172 & .237 & .329\\
CIFAR-100 images in own superclass node & .375 & .524 & .618\\
ImageNet-1k leaf linear probe / 20-NN & .804 / .743 & .804 / .741 & .803 / .734\\
ImageNet-1k parent (middle) linear probe & .833 & .843 & .842\\
CIFAR-100 leaf linear probe & .913 & .912 & .911\\
FGVC-Aircraft leaf linear probe & .761 & .776 & .776\\
\bottomrule
\end{tabular}
\end{table}

Fine-tuning repairs the late-block loss: placement in the WordNet middle
level rises to .346, above DINOv2-L's own peak at block 23 (.329), and parent
organization rises, while linear-probe accuracy is unchanged; \(A\) also rises on CIFAR-100, which is not
used during fine-tuning. A significant amount of the gain already comes from the finer-level
term alone. The coarser-level term adds parent organization (\(A\) on
ImageNet-1k .276 against .195, CIFAR-100 superclass placement .618 against
.524), but not agreement with the whole tree: coarse placement, the
cophenetic correlation, and the severity of the probe's errors stay at the
level of the flat control. On ImageNet-R, outside the training domain, a single-seed run lowers the
leaf linear probe from .834 to .796 and the 20-NN accuracy from .751 to .668.}

\rev{\paragraph{Models without a late-block loss.} With the same protocol and
hyperparameters, the objective raises \(A\) on ImageNet-1k and CIFAR-100 in
MoCo v3-B and CLIP-B/16, whose agreement with WordNet does not fall in the last
blocks (\cref{tab:depth-agreement,tab:finetune-controls}), but changes WordNet
middle placement by less than .01 in every seed, against \(+.047\) to
\(+.058\) in DINOv2-L. The objective thus raises parent organization in all
three models and restores agreement with WordNet where the last blocks lose
it.}

\begin{table}[H]
\centering
\scriptsize
\caption{\rev{The same label-free fine-tuning on two models without a
late-block loss of agreement; mean over three seeds (standard deviations at
most 0.008).}}
\label{tab:finetune-controls}
\setlength{\tabcolsep}{4pt}
\begin{tabular}{@{}lrrrrrr@{}}
\toprule
& \multicolumn{3}{c}{MoCo v3-B} & \multicolumn{3}{c}{CLIP-B/16}\\
\cmidrule(lr){2-4}\cmidrule(lr){5-7}
& checkpoint & flat & hierarchical & checkpoint & flat & hierarchical\\
\midrule
ImageNet-1k \(A\), class / middle & .320 & .354 & .399 & .541 & .558 & .593\\
ImageNet-1k images in own WordNet middle node & .277 & .287 & .282 & .298 & .301 & .298\\
ImageNet-1k images in own WordNet coarse node & .206 & .220 & .214 & .214 & .216 & .214\\
ImageNet-1k cophenetic correlation & .186 & .203 & .193 & .215 & .215 & .218\\
CIFAR-100 \(A\), class / superclass & .415 & .438 & .476 & .496 & .535 & .553\\
CIFAR-100 images in own superclass node & .530 & .502 & .513 & .485 & .440 & .442\\
ImageNet-1k leaf linear probe & .672 & .679 & .675 & .672 & .667 & .664\\
ImageNet-R leaf linear probe & .425 & .435 & .434 & .653 & .624 & .614\\
\bottomrule
\end{tabular}
\end{table}

\ifapps
\subsection{Learner error structure}
\label{app:learners}

\rev{Across the 15 relations measured in pretrained representations
(\cref{fig:errors}), \(z(A)\) on the profile third and the
excess have Spearman correlation 0.73 (\(p=0.002\)); probe accuracy alone
correlates with the excess at 0.16, and the partial correlation controlling
for it is 0.73. For the severity of the errors (\cref{sec:learners}) the
values are 0.65 (\(p=0.009\)) and 0.65; \(A\) on the same split gives 0.74 and
0.65. Capture-24 cells have 96 windows each
(\(\ge 96\) available; 883 cells). The relations are not independent, since
they share datasets.}

\subsection{Profile-guided shrinkage of class-conditional distributions}
\label{app:shrinkage}

\rev{\Cref{prop:oracle-sharing} predicts the risk of shrinking a few-shot
estimate of a class distribution toward a reference distribution. For each leaf, a profile
split (half of its observations) gives the within-leaf spread \(w\) and the
discrepancy \(D\) of the leaf from each reference: its parent with the leaf
removed, the root, or a size-matched random parent. The other half supplies
\(n\in\{1,2,4,8,16\}\) shots, five draws each, and a held-out test set. The
estimate is the mixture \((1-\lambda)\widehat P_a+\lambda\widehat P_{\rm ref}\),
whose reference pools the shots of the other leaves. The weight is set
without tuning to \(\lambda^*=T/(T+D+S)\), with \(T=w/(2n)\) and \(S\) the
reference's own sampling error. Risk is the held-out energy distance.
Across 40 settings (CIFAR-100, ImageNet-1k, ImageNet-R, and Aircraft, each in
DINOv2-L and RGB, five shot counts):
\begin{itemize}
  \item \(\lambda^*\) is within 3.3\% of the oracle weight chosen on test data
  (median gap 0.0\%);
  \item the predicted risk identifies the best reference in all 40 settings,
  and predicts the risk level within 1.2\% at the median (worst case 29\%,
  root sharing in raw pixels);
  \item the supplied parent beats a size-matched random parent in 67 of 70
  comparisons.
\end{itemize}
The root is the best reference in 33 settings. The parent is best where the
profile shows little innovation and strong organization, for example Aircraft
variants under their family in DINOv2-L (\(F=0.008\)), where the parent reduces the
8-shot risk to 41\% of the unshrunk estimate against 75\% for the root.
The weight minimizes the estimation risk of the class distribution, not
classification error; few-shot accuracy changes by about \(\pm2\) points in
most settings and drops at one or two shots on ImageNet-R.}

\ifhcsc
\subsection{Hierarchical self-supervised fine-tuning}
\label{app:hcsc}

\rev{\paragraph{Methods.} HCSC and HIRL are ported from their official
implementations for single-GPU fine-tuning of the upper part of a pretrained
encoder; the lower part stays frozen. The common base is MoCo v2: a query
encoder and a momentum key encoder (momentum 0.99), each with a two-layer MLP
head to 128 dimensions, a queue of 4{,}096 keys, and InfoNCE at temperature
0.2. Both methods build a three-level prototype tree by hierarchical
\(k\)-means on the key-encoder features of unaugmented inputs and rebuild it
before every epoch after a warm-up of 10\% of the epochs (officially 20 of
200). HCSC adds instance and prototype selection; HIRL adds one MLP head per
level and discriminates each example's path in the tree from 1{,}000 sampled
negative paths. Cluster numbers follow the official ImageNet settings in
proportion to the sample size \(N\) (HCSC 3{,}000/2{,}000/1{,}000 and HIRL
30{,}000/10{,}000/1{,}000 per 1.28M images, at least 4); HCSC on ImageNet-1k
uses the official numbers unchanged. Unit tests check that each port's loss
equals a transcription of the official function and that, without clusters,
both reduce exactly to our MoCo v2 runs. Deviations from the official
pretraining: fine-tuning instead of training from scratch, AdamW, \(k\)-means
in PyTorch instead of faiss, and no shuffle-BN.

\paragraph{Training.} AdamW (weight decay \(10^{-4}\)) with learning rate
\(5\cdot10^{-5}\) for the encoder (\(3\cdot10^{-5}\) for Qwen3, the
unsupervised SimCSE value) and \(10^{-3}\) for the heads, cosine schedule, 20
epochs, seeds 0--2. A method and its base share encoder, data, views,
schedule, and seed (\cref{tab:hcsc-setup}). Except on ImageNet-1k, the methods
are fine-tuned on the unlabeled evaluation sample itself; labels enter only in
the evaluation.

\begin{table}[H]
\centering
\scriptsize
\caption{\rev{Arms of \cref{sec:hcsc}. Trained part: the upper layers that are
fine-tuned; the rest of the encoder is frozen.}}
\label{tab:hcsc-setup}
\begin{tabular}{@{}lllll@{}}
\toprule
Data & Encoder (trained part) & \(N\) (unlabeled) & Views & Batch\\
\midrule
HD audio & HuBERT-base, WavLM-base+ (6 of 12 layers) & 10{,}420 & 1-s crops, gain, noise (15--35 dB) & 128\\
Capture-24 & harnet10 (3 of 5 stages) & 114{,}237 & rotation, scaling, jitter, shift & 256\\
CIFAR-100 & MoCo v3 ViT-B/16 (6 of 12 blocks) & 24{,}000 & resized crop, flip, color, grayscale & 256\\
ImageNet-1k & MoCo v3 ViT-B/16 (6 of 12 blocks) & 50{,}000 train & resized crop, flip, color, grayscale & 256\\
Amazon & Qwen3-Embedding-4B (6 of 36 blocks) & 27{,}120 & dropout 0.1 (SimCSE) & 128\\
\bottomrule
\end{tabular}
\end{table}

\paragraph{Evaluation.} We evaluate the pooled query-encoder output before
the head. Probes train on one third of every leaf and are tested on another
(\cref{sec:learners}); on ImageNet-1k they train on the 50{,}000 training
images and are tested on the paper's validation sample. The 1-shot probe uses
one training example per parent (mean over five draws). A random grouping permutes the parents over the children, keeping
the parent sizes, and is read out from the same features with the same code.
The verdict of each parent is that of the test on the pretrained
representation before fine-tuning. Leaf accuracy is the top-1 of a linear
probe (MoCo v2: 99.7 and 99.4\% on HD audio, 14.9\% on Capture-24, 82.1\% on
CIFAR-100, 64.8\% on ImageNet-1k, 36.1\% on Amazon).}
\fi
\fi